\pdfmapfile{+fonts.map}

\documentclass{article}
\PassOptionsToPackage{numbers,sort&compress}{natbib}
\usepackage[main,final]{neurips_2026}

\usepackage{algorithmic}
\usepackage{algorithm}
\usepackage{xcolor} 
\usepackage{colortbl}
\usepackage{multirow}
\usepackage{multicol}
\usepackage{makecell}
\usepackage{booktabs}
\usepackage{graphicx}
\usepackage{subcaption}
\usepackage{listings}
\usepackage[skins, breakable, many]{tcolorbox}
\tcbuselibrary{listings}
\usepackage{amsmath}
\usepackage{pifont}

\usepackage[normalem]{ulem}

\usepackage[utf8]{inputenc}
\usepackage[T1]{fontenc}
\usepackage{hyperref}
\usepackage{url}
\usepackage{amsfonts}
\usepackage{nicefrac}
\usepackage{microtype}

\title{Coarse-to-Refine: Trajectory Self-Refinement in\\
Single Autoregressive Pass for Driving VLA}

\author{
Canyu Chen$^{1,3}$\thanks{Equal contribution:\texttt{
\{chencanyu,guangbuaa\}@buaa.edu.cn}} \quad
Yuguang Yang$^{2,3}$\footnotemark[1] \quad
Jianing Pang$^{7}$ \quad
Zhewen Tan$^{7}$ \\
Cheng Chi$^{4}$ \quad
Chunyang Liu$^{5}$ \quad
Kehua Sheng$^{5}$ \quad
Linlin Yang$^{6}$ \\
Xiaoyan Luo$^{8}$
\quad
Bo Zhang$^{5}$\thanks{Corresponding authors: \texttt{zhangbo@didiglobal.com},  \texttt{wangyan@air.tsinghua.edu.cn},
\texttt{bczhang@buaa.edu.cn}} \quad
Yan Wang$^{3}$\footnotemark[2] \quad
Baochang Zhang$^{9}$\footnotemark[2] \\
\\
$^{1}$National College for Excellent Engineers, Beihang University \\
$^{2}$School of Electronic and Information Engineering, Beihang University\\
$^{3}$Institute for AI Industry Research,   Tsinghua University \\ 
$^{4}$School of Information, Renmin University of China \quad
$^{5}$DiDi \\
$^{6}$State Key Laboratory of Media Convergence and Communication, \\
Communication University of China \\
\{$^{7}$School of Computer Science and Engineering, $^{8}$School of Astronautics, \\ $^{9}$ Beihang University Hangzhou Innovation Research Institute \}, Beihang University 
}

\makeatletter
\let\Gread@transgrouptrue\Gread@transgroupfalse
\makeatother

\begin{document}

\maketitle

\begin{abstract}
Vision-language-action (VLA) models have emerged as a promising paradigm
for autonomous driving trajectory planning.
While explicit test-time thinking
has driven mainstream progress in Large Language Models (LLMs),
how to effectively utilize reasoning
in driving VLA remains unsettled.
We revisit this gap through Coarse-to-Refine (C2R),
a trajectory self-refinement framework for driving VLA
that completes refinement in a single autoregressive pass.
C2R first predicts a coarse trajectory,
performs explicit reasoning over it,
and then generates a refined trajectory autoregressively.
We show that the refinement formulation itself
drives Imitation Learning improvement
while enabling Reinforcement Learning
to utilize reasoning content
for further optimization.
C2R establishes VLA state-of-the-art performance
across standard and challenging benchmarks,
achieving 92.1 PDMS on NAVSIM v1,
90.4 EPDMS$^\dagger$\footnote{EPDMS$^\dagger$
denotes the bug-fixed EPDMS metric released by the official repository of NAVSIM v2.} on NAVSIM v2,
and 49.6 EPDMS on NavHard.
Code is available at \url{https://mashiroln.github.io/coarse2refine/}.
\end{abstract}

\section{Introduction}
\label{sec:intro}

Vision-Language-Action (VLA) models formulate autonomous driving
as a unified multimodal control problem
that integrates perception, language understanding,
and trajectory planning.
They have shown strong potential for end-to-end driving
by exploiting pretrained knowledge and language reasoning.
Recent methods including Senna~\cite{jiang2024senna},
DriveVLM~\cite{tian2024drivevlm},
AutoVLA~\cite{zhou2025autovla}, and
AdaThinkDrive~\cite{luo2025adathinkdrive}
aim to harness the reasoning abilities of Large Language Models (LLMs)
by inserting scene descriptions, risk assessments,
or meta-action predictions ahead of the planned trajectory,
thereby enhancing the quality of planning.

However, how reasoning should enter trajectory planning
in driving VLA remains unsettled.
Existing methods largely split into explicit and implicit designs.
Explicit-reasoning
methods~\cite{zhou2025autovla,li2025recogdrive,liu2025reasonplan}
enrich reasoning content
with auxiliary tasks and supervision signals,
whereas implicit-reasoning methods such as
ColaVLA~\cite{peng2025colavla} and
NoRD~\cite{rawal2026nord}
compress reasoning into latent representations
or remove language reasoning altogether.
Inspired by the pivotal role of explicit test-time thinking
in advancing LLMs, our work re-examines explicit reasoning
in driving VLA and seeks to unlock its potential
for trajectory planning.

\begin{figure*}[t]
    \centering
    \setlength{\fboxsep}{0pt}
    \includegraphics[width=\columnwidth]{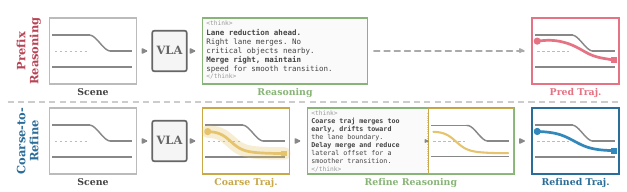}
    \caption{Trajectory planning formulations
    in autoregressive VLAs.
    In \textbf{Prefix Reasoning} (top),
    reasoning precedes the trajectory
    and describes the driving scene.
    In \textbf{Coarse-to-Refine} (bottom),
    a coarse trajectory is generated first,
    and reasoning guides its refinement
    into the final trajectory.}
    \label{fig:teaser}
    \vspace{-10pt}
\end{figure*}

Most explicit-reasoning driving VLAs adopt
\textbf{Prefix Reasoning}:
the model generates reasoning before predicting the trajectory
and uses it as prefix context.
Prior work mainly enriches what the model reasons about,
without changing how reasoning enters trajectory prediction.
As a result, reasoning remains only loosely coupled
with trajectory generation.
If a trajectory draft is generated first,
reasoning shifts to assessing a concrete plan,
and each part of the response
takes on a simpler, more direct role.
To better utilize explicit reasoning in trajectory planning,
we propose \textbf{Coarse-to-Refine (C2R)},
an autoregressive trajectory self-refinement framework
for driving VLA.
Specifically, C2R first drafts a coarse trajectory,
uses explicit reasoning to assess and revise the draft,
and then outputs the refined trajectory.
Reasoning thus shifts from prefix context
to an intermediate refinement step.
Unlike ELF-VLA~\cite{luo2026elfvla} and
DriveFine~\cite{sun2026drivefine},
which rely on post-hoc feedback loops
or additional planners for refinement,
C2R completes refinement
in a single autoregressive pass.

Training this formulation requires a dataset
of samples
that pair a coarse trajectory with reasoning
and a revised trajectory,
which serves as the \textit{refined trajectory}
in the C2R response.
Standard trajectory annotations do not provide such samples.
We therefore train C2R with an IL-to-RL
(Imitation Learning to Reinforcement Learning) pipeline.
During Imitation Learning,
Guided Self-Refinement Synthesis (GSRS)
and supervised fine-tuning are interleaved:
we first train a Prefix Reasoning policy as warmup;
GSRS then uses this policy on the training set
to synthesize the refined trajectories
through sampling, scoring, and selecting;
a strong VLM annotates how each ground-truth (GT) trajectory
should be revised toward the selected trajectory;
and supervised fine-tuning trains C2R on the constructed dataset.
Reinforcement Learning with Verified Reward (RLVR) then
optimizes the final trajectory with segment-weighted SAPO.

Experimental results validate the proposed method:
(i) it achieves state-of-the-art performance
across standard and challenging benchmarks,
attaining 92.1 PDMS on NAVSIM v1,
90.4 EPDMS$^\dagger$ on NAVSIM v2,
and 49.6 EPDMS on NavHard;
(ii) controlled variants in Section~\ref{sec:form_gain}
demonstrate that the C2R formulation
drives IL improvement through refinement,
independently of reasoning content;
mechanistic analyses in Section~\ref{sec:functional}
verify that reasoning is functionally utilized
in trajectory prediction,
providing the basis for RLVR
to further optimize trajectory quality.
Our contributions are summarized as follows:
\begin{itemize}
    \item We propose Coarse-to-Refine (C2R),
    an autoregressive refinement formulation for driving VLA
    that moves explicit reasoning from prefix context
    to a trajectory-revision step.
    \item We develop a practical training pipeline
    that constructs the required training data,
    trains C2R with IL,
    and optimizes the final trajectory with RLVR.
    \item Through ablations
    and mechanistic analyses,
    we show that the C2R formulation
    drives IL improvement through refinement,
    while enabling RLVR to utilize reasoning
    for trajectory optimization.
    The final model achieves VLA state-of-the-art results
    on NAVSIM v1/v2 and NavHard.
\end{itemize}

\section{Related Work}

\paragraph{End-to-End Autonomous Driving.}

End-to-end autonomous driving unifies perception, prediction,
and planning into a single learnable framework~\cite{hu2023planning,
jiang2023vad,chitta2022transfuser,li2024hydra,
liao2025diffusiondrive,jia2025drivetransformer,
xing2025goalflow,guo2025ipad}. Recent work improves
trajectory modeling and optimization through residual
learning~\cite{zheng2025resad}, human-feedback
RL~\cite{li2025finetuning}, generalized
scoring~\cite{li2025gtrs,kirby2025drivor,ang2026clover},
diffusion-based refinement~\cite{sun2026drivefine},
and world model planning~\cite{li2025wote,zheng2025world4drive,
yang2025worldrft}.
Recent driving VLA methods further introduce
Vision-Language Models~(VLMs) into end-to-end driving~\cite{ang2026hybrid,yang2026teach}. Some methods
condition a separate planning module on VLM representations or generated
tokens~\cite{renz2024carllava,li2025recogdrive,fu2025orion,
li2025imagidrive,li2025drivevlaw0}. Others directly decode trajectories
within the VLM sequence, either as text waypoints~\cite{hwang2024emma,xing2025openemma,chiimpromptu,rowe2025poutine,
zhou2025opendrivevla,chen2026devilnarrowpolicyunleashing} or as discrete
action tokens~\cite{wu2024smart,zhou2025autovla}. C2R follows the
\textit{text-waypoint formulation} rather than introducing an extra planner.

\paragraph{Reasoning in Driving VLAs.}

A reasoning process in driving VLA denotes textual or latent intermediate
steps that organize scene understanding and driving decisions before
action generation. Existing work largely adopts {Prefix Reasoning}
by default: reasoning precedes trajectory tokens and acts as context for
action or waypoint generation. {Explicit-Reasoning} methods
instantiate this form with scene descriptions, driving explanations~\cite{jiang2024senna,tian2024drivevlm,
sima2024drivelm,zhou2025autovla,luo2025adathinkdrive,
chen2026devilnarrowpolicyunleashing,
zhao2025sce2drivex,yuan2025autodriver2}. {Implicit-Reasoning}
methods reduce or remove visible reasoning text: ColaVLA
~\cite{peng2025colavla} compresses language reasoning into cognitive
latent representations, NoRD~\cite{rawal2026nord} removes reasoning
tokens, and related latent-reasoning variants are also considered
~\cite{tan2025lcdrive,xie2026flare,luo2026lastvla}.
Together, these methods mainly vary the content or visibility of the reasoning prefix.
C2R instead defines a different causal role for reasoning: it refines a self-generated coarse trajectory, rather than serving as prefix content before trajectory prediction.

\paragraph{Trajectory-Centered Refinement for Planning.}

Trajectory-centered refinement treats the trajectory not only as the final
output, but also as a representation to be modeled, scored or optimized~\cite{zheng2025resad,li2025gtrs,
kirby2025drivor,sun2026drivefine,zheng2025world4drive,
yang2025worldrft, luo2026elfvla}. LLMs have explored self-refinement
through draft-feedback-correction loops~\cite{madaan2023selfrefine,
shinn2023reflexion,kamoi2024selfcorrection}, while embodied VLA has
explored action-level refinement~\cite{zhong2025acotvla,
huang2025thinkact,cao2026evodrivevla}. In driving, a trajectory is a natural refinement target: it already specifies the planned
motion and can be directly assessed by planning metrics.
C2R further internalizes refinement
into the policy sequence itself,
completing coarse-to-refined trajectory prediction
in a single autoregressive pass.

\section{Method}
\label{sec:method}

We present C2R in three parts:
Section~\ref{sec:formulation} formalizes
the response formulation for text-waypoint generation
(Figure~\ref{fig:pipeline}(a));
Section~\ref{sec:il} describes data construction
and IL training;
and Section~\ref{sec:rlvr} presents RLVR optimization
and inference.

\subsection{Coarse-to-Refine Formulation}
\label{sec:formulation}

\paragraph{Trajectory Planning Setup.}
For each driving scene, the policy observes
a scene input $\mathcal{X}$,
including camera/sensor observations,
a navigation command, and current ego state,
and predicts a future ego trajectory
$\tau=\{w_k\}_{k=1}^{K}$.
Each waypoint $w_k=(x_k,y_k,\psi_k)$
specifies an ego-frame pose, where
$x$ and $y$ denote forward and left displacement,
and $\psi$ denotes heading.
In our experiments, the trajectory spans four seconds
at 2\,Hz ($K=8$).
We serialize the waypoints into ordinary text tokens
and train a VLA policy $\pi_\theta$
to generate the response autoregressively.

\paragraph{From Prefix Reasoning to C2R.}
Existing explicit-reasoning VLA systems~\cite{zhou2025autovla,liu2025reasonplan}
commonly follow the Prefix Reasoning formulation:
reasoning $R$ is generated before
the trajectory $\tau$:
\begin{equation}
p_\theta(R,\tau\mid \mathcal{X})
=p_\theta(R\mid \mathcal{X})\,
 p_\theta(\tau\mid \mathcal{X},R).
\label{eq:pr}
\end{equation}
Under SFT teacher forcing,
each token $y_t$ is predicted
with the ground-truth prefix $y_{<t}$ visible,
so the response formulation determines
which labeled fields each token can access during training.
In Prefix Reasoning,
trajectory tokens are trained
with ground-truth reasoning visible,
allowing shortcuts through this prefix.
C2R follows
\texttt{coarse trajectory} $\rightarrow$
\texttt{reasoning} $\rightarrow$
\texttt{refined trajectory}:
the coarse trajectory $\tau^c$ is a scene-conditioned draft
learned without reasoning dependency,
and the refined trajectory $\tau^f$ is generated
after both the coarse draft and reasoning,
leveraging the maximum preceding context
in a single autoregressive pass:
\begin{equation}
p_\theta(\tau^c,R^{\rm ref},\tau^f\mid \mathcal{X})
=p_\theta(\tau^c\mid \mathcal{X})\,
 p_\theta(R^{\rm ref}\mid \mathcal{X},\tau^c)\,
 p_\theta(\tau^f\mid \mathcal{X},\tau^c,R^{\rm ref}).
\label{eq:c2r}
\end{equation}

\begin{figure*}[t]
    \centering
    \includegraphics[width=\linewidth]{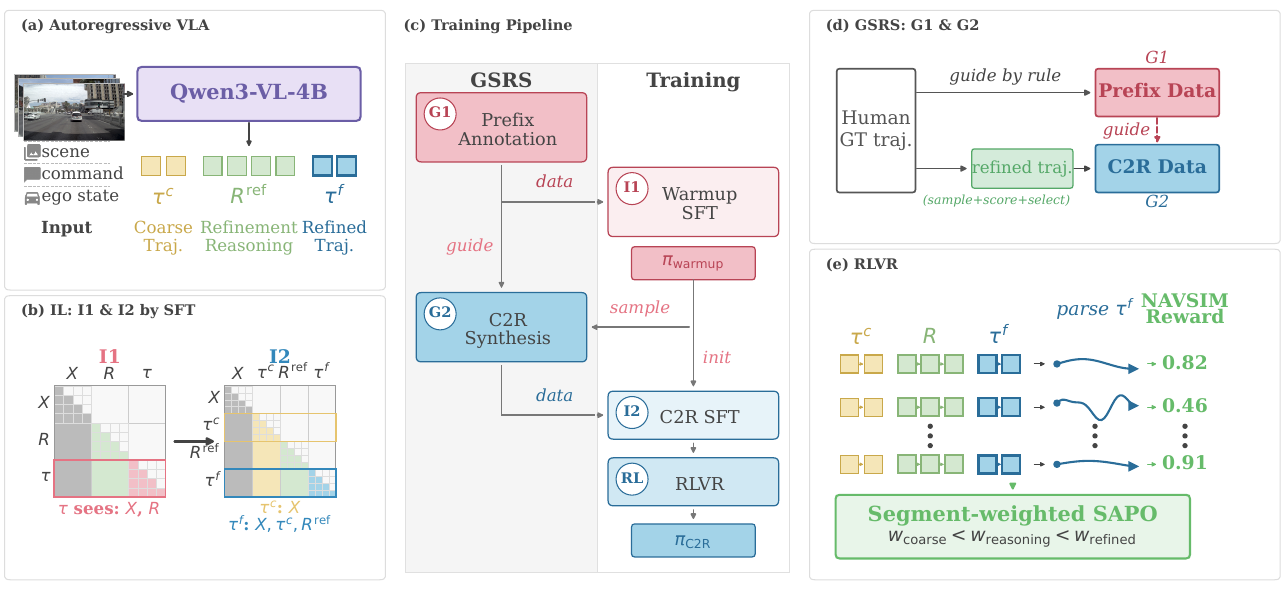}
    \caption{Overview of C2R.
  (a)~The autoregressive VLA generates
  coarse trajectory $\tau^c$,
  refinement reasoning $R^{\rm ref}$,
  and refined trajectory $\tau^f$ in a single pass.
  The training pipeline~(c)
  interleaves GSRS data construction (G1, G2)
  with IL training (I1, I2).
  G1 annotates Prefix reasoning for I1,
  which produces the warmup policy $\pi_{\rm warmup}$;
  $\pi_{\rm warmup}$ then both
  supplies trajectory candidates
  for G2 to synthesize C2R data
  and initializes I2 for C2R training.
  (d)~shows how G1 and G2
  construct the training data,
  and the causal masks in~(b) illustrate
  the context visible to each field
  under I1 and I2.
  After IL, RLVR~(e) optimizes $\tau^f$
  with Segment-Weighted SAPO.}
    \label{fig:pipeline}
    \vspace{-15pt}
\end{figure*}

This formulation gives each field a simpler role.
The coarse trajectory $\tau^c$ captures scene input directly
without relying on reasoning;
reasoning $R^{\rm ref}$ assesses a concrete draft
rather than planning before any trajectory exists;
and the refined trajectory $\tau^f$ applies this assessment
as a correction to the draft.
In C2R, $\tau^c$ appears first in the response,
predicted from $\mathcal{X}$ alone
with no ground-truth labels visible in its context,
unlike Prefix Reasoning
where trajectory tokens see labeled reasoning
(Figure~\ref{fig:pipeline}(b)).

\subsection{Data Construction and Imitation Learning}
\label{sec:il}

Equation~\ref{eq:c2r} formulates C2R as autoregressive generation
of $(\tau^c,R^{\rm ref},\tau^f)$,
while standard datasets provide only $\tau$.
Thus, training requires the missing
refined trajectory $\tau^f$
and refinement reasoning $R^{\rm ref}$.
We obtain these components through GSRS
and learn C2R through IL implemented by SFT.
The pipeline interleaves GSRS data construction
and IL training
(Figure~\ref{fig:pipeline}(c)):
\textbf{G1: Prefix Annotation}
precedes \textbf{I1: Warmup SFT},
which enables \textbf{G2: C2R Synthesis}
before \textbf{I2: C2R SFT}.

\paragraph{Chain-of-Thought Schema.}
Following prior driving chain-of-thought designs
such as Poutine~\cite{rowe2025poutine},
reasoning contains three fields.
In Prefix Reasoning, reasoning follows
\texttt{critical objects} $\rightarrow$
\texttt{meta behavior} $\rightarrow$
\texttt{action explanation};
in C2R, it follows
\texttt{critical objects} $\rightarrow$
\texttt{meta behavior} $\rightarrow$
\texttt{refinement explanation},
where the explanation describes how to adjust
the coarse trajectory rather than the planned action.

\paragraph{Guided Self-Refinement Synthesis (GSRS).}
GSRS constructs the C2R supervision
on the training split through G1 and G2
(Figure~\ref{fig:pipeline}(d)).
\textbf{G1: Prefix Annotation.}
Rule proposals for \texttt{critical objects}
and \texttt{meta behavior}
guide a strong VLM (Qwen3-VL-235B)
to verify these proposals and produce Prefix reasoning annotations
alongside the human GT trajectory $\tau$.
\textbf{G2: C2R Synthesis.}
After Warmup SFT trains $\pi_{\rm warmup}$,
GSRS samples candidate trajectories from it
for each training scene,
scores these trajectories with the standard NAVSIM scorer,
and selects the best candidate as the refined trajectory $\tau^f$.
The human GT trajectory is used as the coarse trajectory $\tau^c$,
where ``coarse'' denotes its position
as the first trajectory in the C2R response,
and the VLM labels refinement reasoning $R^{\rm ref}$
from $\tau^c$ to $\tau^f$.
G1 Prefix annotations guide
\texttt{critical objects} and \texttt{meta behavior},
while the VLM may revise them
when $\tau^f$ implies a different refinement behavior.
More details are in Appendix~\ref{app:gsrs}.

\paragraph{Imitation Learning via Supervised Fine-Tuning.}
In autoregressive VLA,
IL is implemented as SFT
over the response format used in each training pass.
We train C2R with two SFT passes
(Figure~\ref{fig:pipeline}(b))
with the standard assistant-only
next-token objective:
\begin{equation}
\mathcal{L}_{\rm SFT}
=-\sum_t m_t\log p_\theta(y_t^*\mid \mathcal{X},y_{<t}^*),
\label{eq:sft}
\end{equation}
where $m_t$ masks non-assistant tokens.
\textbf{I1: Warmup SFT}
(Figure~\ref{fig:pipeline}(b))
trains a Prefix Reasoning policy
on the Prefix annotations from G1,
teaching the base VLA to generate reasoning
and text-waypoint trajectories;
this pass produces $\pi_{\rm warmup}$,
which is used both for candidate sampling above
and as the initialization for I2.
\textbf{I2: C2R SFT}
(Figure~\ref{fig:pipeline}(b))
trains on the C2R response format
$y_{\rm C2R}=(\tau^c, R^{\rm ref}, \tau^f)$,
so the policy learns the generation process
defined in Eq.~\ref{eq:c2r}.

\subsection{RLVR and Inference}
\label{sec:rlvr}
After IL, RLVR further optimizes the final trajectory $\tau^f$
using the NAVSIM score as a verified reward
(Figure~\ref{fig:pipeline}(e)).
Because the response contains multiple segments,
we weight token updates by segment
while assigning reward only from $\tau^f$.

\paragraph{RLVR Reward.}
Following GRPO~\cite{shao2024deepseekmath},
the policy samples a group of $G$ responses
per input $\mathcal{X}$,
and the group-relative advantage $A_i$ is computed
by normalizing rewards within each group.
In each response, the policy generates its own coarse
trajectory $\tau^c$, followed by refinement reasoning
$R^{\rm ref}$ and the refined trajectory $\tau^f$.
A reward parser extracts $\tau^f$
from each response
and assigns
$\mathcal{R}(\mathcal{X},y)=\mathcal{S}_{\mathrm{nav}}(\tau^f;\mathcal{X})$
if the response is parseable, and $0$ otherwise.
Rewarding only $\tau^f$ avoids reward-hacking,
while earlier segments remain autoregressive context
for refinement.

\paragraph{Segment-Weighted SAPO (SWSAPO).}
We adopt SAPO~\cite{gao2025softadaptivepolicyoptimization}
which uses a soft sigmoid gate $g_\alpha(r_t)
= \frac{4}{\alpha}\sigma\!\left(\alpha(r_t - 1)\right)$ to replace GRPO's hard importance-ratio clipping,
continuously attenuating
off-policy token gradients,
where $t$ indexes tokens in the response,
$r_t$ is the token-level likelihood ratio,
and $\alpha$ is a sharpness hyperparameter.
In C2R, each response contains three segments
($\tau^c$, $R^{\rm ref}$, and $\tau^f$)
with different roles relative to the reward.
We assign per-segment weights to the SAPO loss:
\begin{equation}
\mathcal{L}_{\rm SWSAPO}
=-\frac{1}{\sum_t m_t}
\sum_t m_t\,A\,g_{\alpha}(r_t)\,w_{s(t)},
\quad w_{\rm coarse} < w_{\rm reasoning} < w_{\rm refined},
\label{eq:swsapo}
\end{equation}
aligning token-level gradient magnitude
with proximity to the rewarded trajectory.
This improves RLVR training stability
while keeping the reward computed only from $\tau^f$.

\paragraph{Inference.}
At inference time, C2R uses the same formulation:
given only $\mathcal{X}$,
the policy autoregressively generates
$\tau^c$, $R^{\rm ref}$, and $\tau^f$ in a single pass.
The coarse trajectory is generated by the policy itself,
not prefilled by an external planner,
and no post-process refinement loop is used.
Only $\tau^f$ is used as the final planning output,
realizing trajectory self-refinement
in a single autoregressive pass.

\begin{table*}[t]
\centering
\caption{Comparison on NAVSIM v1 NavTest.
C and L denote camera views and LiDAR, respectively.
$^\star$~denotes concurrent work.
The best and second-best results are
\textbf{bolded} and \underline{underlined}, respectively.}
\label{tab:v1}
\resizebox{\textwidth}{!}{%
\begin{tabular}{llcccccccc}
\toprule
& Base Model & Ref & Sensors
& NC$\uparrow$ & DAC$\uparrow$ & EP$\uparrow$
& TTC$\uparrow$ & C$\uparrow$ & PDMS$\uparrow$ \\
\midrule
\multicolumn{10}{l}{\textbf{\textit{Classical E2E}}} \\
UniAD~\cite{hu2023planning}
& -- & CVPR'23 & 6$\times$C
& 97.7 & 92.8 & 79.2 & 92.8 & 100.0 & 84.0 \\
DiffusionDrive~\cite{liao2025diffusiondrive}
& -- & CVPR'25 & 3$\times$C+L
& 98.2 & 96.2 & 82.2 & 94.7 & 100.0 & 88.1 \\
WoTE~\cite{li2025wote}
& -- & ICCV'25 & 3$\times$C+L
& 98.5 & 96.8 & 81.9 & 94.4 & 99.9 & 88.3 \\
DiffusionDriveV2~\cite{zou2025diffusiondrivev2}
& -- & arXiv'25 & 3$\times$C+L
& 98.3 & 97.9 & 87.5 & 94.8 & 99.9 & 91.2 \\
\midrule
\multicolumn{10}{l}{\textbf{\textit{Planner-Based VLA}}} \\
ImagiDrive-S~\cite{li2025imagidrive}
& InternVL2.5-4B & ICRA'26 & 1$\times$C
& 98.6 & 96.2 & 80.5 & 94.5 & 100.0 & 87.4 \\
DriveVLA-W0~\cite{li2025drivevlaw0}
& Emu3-8B & ICLR'26 & 1$\times$C
& 98.7 & \textbf{99.1} & 83.3 & 95.3 & 99.3 & 90.2 \\
ReCogDrive~\cite{li2025recogdrive}
& InternVL3-8B & ICLR'26 & 3$\times$C
& 97.9 & 97.3 & 87.3 & 94.9 & 100.0 & 90.8 \\
DriveFine$^\star$~\cite{sun2026drivefine}
& LLaDA-8B & arXiv'26 & 1$\times$C
& \underline{98.8} & \underline{98.6} & 86.9 & 96.2 & 100.0 & \underline{91.8} \\
\midrule
\multicolumn{10}{l}{\textbf{\textit{Explicit Reasoning VLA}}} \\
AutoVLA~\cite{zhou2025autovla}
& Qwen2.5-VL-3B & NeurIPS'25 & 3$\times$C
& 98.4 & 95.6 & 81.9 & \textbf{98.0} & 99.9 & 89.1 \\
AutoDrive-R$^2$~\cite{yuan2025autodriver2}
& Qwen2.5-VL-7B & ICLR'26 & 1$\times$C
& 98.5 & 95.9 & 82.7 & 95.4 & 100.0 & 89.1 \\
AdaThinkDrive~\cite{luo2025adathinkdrive}
& InternVL3-8B & ICRA'26 & 1$\times$C
& 98.4 & 97.8 & 84.4 & 95.2 & 100.0 & 90.3 \\
Curious-VLA$^\star$~\cite{chen2026devilnarrowpolicyunleashing}
& Qwen2.5-VL-3B & CVPR'26 & 1$\times$C
& 98.4 & 96.9 & \underline{88.5} & \underline{97.9} & 98.1 & 90.3 \\
ELF-VLA$^\star$~\cite{luo2026elfvla}
& InternVL3-8B & CVPR'26 & 1$\times$C
& \textbf{98.9} & 98.1 & 85.3 & 96.0 & 100.0 & 91.0 \\
\midrule
\multicolumn{10}{l}{\textbf{\textit{Implicit Reasoning VLA}}} \\
NoRD~\cite{rawal2026nord}
& Qwen2.5-VL-3B & CVPR'26 & 1$\times$C
& 97.6 & 94.9 & 79.3 & 93.5 & 100.0 & 85.6 \\
OneDrive$^\star$~\cite{zhang2026onedrive}
& InternVL3-2B & arXiv'26 & 6$\times$C
& 98.4 & 95.2 & 81.1 & 94.9 & 100.0 & 86.8 \\
LaST-VLA$^\star$~\cite{luo2026lastvla}
& InternVL3-8B & arXiv'26 & 1$\times$C
& 98.7 & 97.9 & 86.8 & 95.6 & 100.0 & 91.3 \\
FLARE~\cite{xie2026flare}
& Qwen3-VL-4B & arXiv'26 & 1$\times$C
& 98.5 & 98.4 & 86.0 & 96.0 & 100.0 & 91.4 \\
\midrule
\multicolumn{10}{l}{\textbf{\textit{Ours}}} \\
Prefix Reasoning(baseline)
& Qwen3-VL-4B & -- & 1$\times$C
& 97.8 & 95.1 & 80.4 & 94.5 & 100.0 & 86.5 \\
\textbf{Coarse-to-Refine (C2R)}
& Qwen3-VL-4B & -- & 1$\times$C
& \underline{98.8} & 97.9 & \textbf{89.0} & 95.4 & 100.0 & \textbf{92.1} \\
\bottomrule
\end{tabular}}
\vspace{-10pt}
\end{table*}

\section{Experiments}
\label{sec:exp}

\begin{table*}[t]
\centering
\footnotesize
\caption{Comparison on NAVSIM v2 NavTest.
$^\dagger$~denotes scores evaluated with the bug-fixed EPDMS metric
released by the NAVSIM v2 authors.
$^\star$~denotes concurrent work.
The best and second-best results are
\textbf{bolded} and \underline{underlined}, respectively.}
\label{tab:v2}
\resizebox{\textwidth}{!}{%
\begin{tabular}{lcccccccccc}
\toprule
& NC$\uparrow$ & DAC$\uparrow$ & DDC$\uparrow$ & TLC$\uparrow$
& EP$\uparrow$ & TTC$\uparrow$ & LK$\uparrow$
& C$\uparrow$ & EC$\uparrow$ & EPDMS$\uparrow$ \\
\midrule
\textcolor{gray}{Human GT}~\cite{dauner2024navsim}
& \textcolor{gray}{100.0} & \textcolor{gray}{100.0}
& \textcolor{gray}{99.8} & \textcolor{gray}{100.0}
& \textcolor{gray}{87.4} & \textcolor{gray}{100.0}
& \textcolor{gray}{100.0} & \textcolor{gray}{98.1}
& \textcolor{gray}{100.0}
& \textcolor{gray}{90.3}~{\scriptsize\textcolor{gray}{($^\dagger$95.5)}} \\
\midrule
\multicolumn{11}{l}{\textbf{\textit{End-to-End}}} \\
TransFuser~\cite{chitta2022transfuser}
& 96.9 & 89.9 & 97.8 & 99.7
& 87.1 & 95.4 & 92.7
& \underline{98.3} & 87.2 & 76.7 \\
DriveSuprim~\cite{yao2025drivesuprim}
& 97.5 & 96.5 & \underline{99.4} & 99.6
& 88.4 & 96.6 & 95.5
& \underline{98.3} & 77.0 & 83.1 \\
DiffusionDrive~\cite{liao2025diffusiondrive}
& 98.2 & 95.9 & \underline{99.4} & 99.8
& 87.5 & 97.3 & 96.8
& \underline{98.3} & \underline{87.7} & 84.5 \\
DiffusionDriveV2~\cite{zou2025diffusiondrivev2}
& 97.7 & 96.6 & 99.2 & 99.8
& 88.9 & 97.2 & 96.0
& 97.8 & \textbf{91.0} & 85.5 \\
\midrule
\multicolumn{11}{l}{\textbf{\textit{VLA}}} \\
ReCogDrive~\cite{li2025recogdrive}
& 98.3 & 95.2 & \textbf{99.5} & 99.8
& 87.1 & 97.5 & 96.6
& \underline{98.3} & 86.5 & 83.6 \\
Curious-VLA$^\star$~\cite{chen2026devilnarrowpolicyunleashing}
& 98.4 & 96.9 & 99.2 & 99.8
& 88.5 & 97.9 & \underline{96.9}
& 98.1 & 81.5 & 85.3 \\
DriveVLA-W0~\cite{li2025drivevlaw0}
& \textbf{99.0} & \textbf{98.4} & 99.3 & \textbf{99.9}
& 87.0 & 97.8 & 93.2
& 97.9 & 58.9 & 86.5 \\
FLARE~\cite{xie2026flare}
& 98.8 & 96.6 & \textbf{99.5} & \textbf{99.9}
& 87.9 & \underline{98.2} & 95.8
& \textbf{98.4} & 87.5 & 86.3 \\
DriveFine$^\star$~\cite{sun2026drivefine}
& 98.7 & 97.3 & 98.8 & 99.8
& 88.2 & 97.8 & \textbf{97.7}
& \textbf{98.4} & 84.7
& \underline{87.1}~{\scriptsize($^\dagger$\underline{89.7})} \\
LaST-VLA$^\star$~\cite{luo2026lastvla}
& 98.7 & \underline{97.9} & 99.2 & 99.7
& \underline{90.3} & \underline{98.2} & 96.6
& \underline{98.3} & 86.3 & \underline{87.1} \\
\midrule
\multicolumn{11}{l}{\textbf{\textit{Ours}}} \\
\textbf{Coarse-to-Refine (C2R)}
& \underline{98.9} & \underline{97.9} & 99.0 & \textbf{99.9}
& \textbf{91.1} & \textbf{98.3} & 96.4
& \underline{98.3} & 83.2
& \textbf{87.2}~{\scriptsize($^\dagger$\textbf{90.4})} \\
\bottomrule
\end{tabular}}
\end{table*}

\begin{table*}[t]
\centering
\caption{Results on NavHard~\cite{cao2025pseudo}.
\textcolor{gray}{Gray} rows denote scorer-based methods.
$^\star$~denotes concurrent work.
$^\ddagger$~denotes VLA-based methods.
Full sub-metric breakdown is in Appendix.}
\label{tab:navhard}
\resizebox{\textwidth}{!}{%
\footnotesize
\begin{tabular}{lc ccccc ccccc ccc}
\toprule
& &
\multicolumn{5}{c}{Stage 1} &
\multicolumn{5}{c}{Stage 2} &
\multicolumn{3}{c}{EPDMS$\uparrow$} \\
\cmidrule(lr){3-7} \cmidrule(lr){8-12} \cmidrule(lr){13-15}
& Extra Data
& NC & DAC & EP & TTC & HC
& NC & DAC & EP & TTC & HC
& Stg.1 & Stg.2 & Final \\
\midrule
PDM-Closed
& --
& 94.4 & 98.8 & 100.0 & 93.5 & 97.7
& 88.1 & 90.6 & 100.0 & 83.1 & 91.5
& -- & -- & 51.3 \\
\midrule
\multicolumn{15}{l}{\textbf{\textit{\textcolor{gray}{Scorer-Based}}}} \\
\rowcolor{gray!10}
\textcolor{gray}{GTRS-D}~\textcolor{gray}{\cite{li2025gtrs}}
& \textcolor{gray}{--}
& \textcolor{gray}{98.9} & \textcolor{gray}{94.9}
& \textcolor{gray}{76.1} & \textcolor{gray}{98.4} & \textcolor{gray}{94.9}
& \textcolor{gray}{89.9} & \textcolor{gray}{90.5}
& \textcolor{gray}{77.6} & \textcolor{gray}{88.5} & \textcolor{gray}{92.0}
& \textcolor{gray}{--} & \textcolor{gray}{--} & \textcolor{gray}{41.9} \\
\rowcolor{gray!10}
\textcolor{gray}{GuideFlow-Scorer}~\textcolor{gray}{\cite{liu2026guideflow}}
& \textcolor{gray}{--}
& \textcolor{gray}{98.8} & \textcolor{gray}{95.5}
& \textcolor{gray}{76.0} & \textcolor{gray}{99.1} & \textcolor{gray}{97.5}
& \textcolor{gray}{88.8} & \textcolor{gray}{89.4}
& \textcolor{gray}{80.3} & \textcolor{gray}{86.7} & \textcolor{gray}{96.9}
& \textcolor{gray}{--} & \textcolor{gray}{--} & \textcolor{gray}{43.0} \\
\rowcolor{gray!10}
\textcolor{gray}{DriveSuprim}~\textcolor{gray}{\cite{yao2025drivesuprim}}
& \textcolor{gray}{--}
& \textcolor{gray}{98.7} & \textcolor{gray}{98.0}
& \textcolor{gray}{75.9} & \textcolor{gray}{98.7} & \textcolor{gray}{97.6}
& \textcolor{gray}{89.5} & \textcolor{gray}{89.6}
& \textcolor{gray}{78.9} & \textcolor{gray}{86.4} & \textcolor{gray}{96.5}
& \textcolor{gray}{--} & \textcolor{gray}{--} & \textcolor{gray}{44.7} \\
\rowcolor{gray!10}
\textcolor{gray}{GTRS-D}~\textcolor{gray}{\cite{li2025gtrs}}
& \textcolor{gray}{+SimScale}
& \textcolor{gray}{99.1} & \textcolor{gray}{98.2}
& \textcolor{gray}{71.9} & \textcolor{gray}{99.3} & \textcolor{gray}{93.8}
& \textcolor{gray}{92.3} & \textcolor{gray}{93.8}
& \textcolor{gray}{75.4} & \textcolor{gray}{90.7} & \textcolor{gray}{95.9}
& \textcolor{gray}{--} & \textcolor{gray}{--} & \textcolor{gray}{47.2} \\
\rowcolor{gray!10}
\textcolor{gray}{DrivoR}~\textcolor{gray}{\cite{kirby2025drivor}}
& \textcolor{gray}{--}
& \textcolor{gray}{98.8} & \textcolor{gray}{95.1}
& \textcolor{gray}{72.6} & \textcolor{gray}{98.7} & \textcolor{gray}{97.6}
& \textcolor{gray}{90.2} & \textcolor{gray}{88.4}
& \textcolor{gray}{70.0} & \textcolor{gray}{88.0} & \textcolor{gray}{98.5}
& \textcolor{gray}{--} & \textcolor{gray}{--} & \textcolor{gray}{48.3} \\
\rowcolor{gray!10}
\textcolor{gray}{DrivoR}~\textcolor{gray}{\cite{kirby2025drivor}}
& \textcolor{gray}{+SimScale}
& \textcolor{gray}{99.1} & \textcolor{gray}{98.2}
& \textcolor{gray}{75.4} & \textcolor{gray}{98.7} & \textcolor{gray}{97.6}
& \textcolor{gray}{92.3} & \textcolor{gray}{91.6}
& \textcolor{gray}{75.7} & \textcolor{gray}{90.6} & \textcolor{gray}{98.4}
& \textcolor{gray}{--} & \textcolor{gray}{--} & \textbf{\textcolor{gray}{54.6}} \\
\rowcolor{gray!10}
\textbf{\textcolor{gray}{Coarse-to-Refine$^\ddagger$}}~{\scriptsize\textcolor{gray}{(Scorer)}}
& \textcolor{gray}{+SimScale}
& \textcolor{gray}{98.4} & \textcolor{gray}{96.9}
& \textcolor{gray}{83.2} & \textcolor{gray}{98.4} & \textcolor{gray}{97.8}
& \textcolor{gray}{93.1} & \textcolor{gray}{86.7}
& \textcolor{gray}{80.8} & \textcolor{gray}{90.1} & \textcolor{gray}{95.6}
& \textcolor{gray}{84.5} & \textcolor{gray}{58.8} & \underline{\textcolor{gray}{49.6}} \\
\midrule
\multicolumn{15}{l}{\textbf{\textit{w/o Extra Data}}} \\
DiffusionDrive~\cite{liao2025diffusiondrive}
& --
& 96.8 & 86.0 & 84.0 & 95.8 & 97.6
& 80.1 & 72.8 & 85.9 & 76.6 & 96.3
& 66.7 & 40.5 & -- \\
GuideFlow~\cite{liu2026guideflow}
& --
& 96.6 & 80.5 & 82.3 & 94.9 & 97.7
& \textbf{87.3} & \textbf{76.7} & 84.3 & \textbf{85.1} & 93.1
& 54.9 & \textbf{47.9} & 27.1 \\
ReCogDrive$^\ddagger$~\cite{li2025recogdrive}
& --
& 97.1 & 80.2 & 83.6 & 95.3 & 97.6
& 78.2 & 69.3 & 86.6 & 73.9 & 96.4
& 68.9 & 37.8 & -- \\
DriveFine$^{\ddagger\star}$~\cite{sun2026drivefine}
& --
& \textbf{97.6} & 90.0 & 84.9 & \textbf{96.7} & 97.6
& 82.1 & 71.3 & 88.1 & 74.3 & \textbf{96.8}
& 74.4 & 41.0 & -- \\
Curious-VLA$^{\ddagger\star}$~\cite{chen2026devilnarrowpolicyunleashing}
& --
& 95.6 & 86.4 & 85.3 & 94.2 & \textbf{97.8}
& 79.5 & 71.0 & 89.5 & 76.2 & 95.7
& 67.8 & 39.4 & 27.6 \\
\textbf{Coarse-to-Refine$^\ddagger$}
& --
& 97.4 & \textbf{90.9} & \textbf{87.6} & 96.0 & \textbf{97.8}
& 79.7 & 71.7 & \textbf{92.5} & 75.5 & 94.8
& \textbf{80.1} & 41.6 & \textbf{34.0} \\
\midrule
\multicolumn{15}{l}{\textbf{\textit{w/ Extra Data}}} \\
LTF~\cite{chitta2022transfuser}
& +SimScale
& 98.0 & 84.4 & 83.6 & \textbf{97.8} & \textbf{97.8}
& 83.0 & 69.4 & \textbf{91.4} & 78.1 & \textbf{95.2}
& 67.5 & 42.4 & 30.2 \\
DiffusionDrive~\cite{liao2025diffusiondrive}
& +SimScale
& 97.1 & 90.9 & 83.8 & 96.0 & 97.6
& 81.6 & 69.3 & 90.3 & 76.9 & 94.9
& 71.5 & 43.5 & 32.8 \\
RAP-DINO~\cite{feng2026rap3d}
& +500k raster
& 97.1 & \textbf{94.4} & 83.9 & 96.9 & 96.4
& 83.2 & \textbf{83.9} & 86.9 & 80.4 & \textbf{95.2}
& -- & -- & 39.6 \\
\textbf{Coarse-to-Refine$^\ddagger$}
& +SimScale
& \textbf{98.2} & 92.7 & \textbf{85.2} & 97.3 & \textbf{97.8}
& \textbf{90.7} & 81.9 & 86.9 & \textbf{87.3} & \textbf{95.2}
& \textbf{80.9} & \textbf{53.3} & \textbf{42.8} \\
\bottomrule
\end{tabular}}
\vspace{-5pt}
\end{table*}

\subsection{Experimental Setup}
\label{sec:setup}

\noindent\textbf{NAVSIM.}
We evaluate on NAVSIM~\cite{dauner2024navsim},
a non-reactive closed-loop planning benchmark on nuPlan~\cite{nuplan}
that scores planned trajectories.
NAVSIM v1 uses PDM Score (PDMS);
v2~\cite{cao2025pseudo} extends it
to EPDMS.
Sub-metric definitions are in Appendix~\ref{app:metrics}.
We report both the original EPDMS and the bug-fixed
EPDMS$^\dagger$,
and use EPDMS$^\dagger$ in all ablations
(Section~\ref{sec:analysis}).

\noindent\textbf{NavHard.}
NavHard~\cite{cao2025pseudo} is a two-stage
pseudo-closed-loop benchmark
for safety-critical scenarios.
Stage~1 evaluates planning on real observations
while background vehicles react
via the Intelligent Driver Model (IDM);
Stage~2 perturbs the ego pose
and renders synthetic observations,
testing robustness under distribution shift.
The final score is the product of per-stage EPDMS.

\noindent\textbf{Implementation.}
C2R is built on Qwen3-VL-4B
with a single front-view camera.
We follow the IL-to-RL training pipeline
described in Sections~\ref{sec:il}--\ref{sec:rlvr},
and adopt Adaptive Diversity-Aware Sampling
(ADAS)~\cite{chen2026devilnarrowpolicyunleashing}
to stabilize RL exploration.
Models are trained on ${\sim}$103K \texttt{navtrain} scenes
by default;
hyperparameters and training schedules
are provided in Appendix~\ref{app:impl}.

\subsection{Main Results}
\label{sec:results}

\noindent\textbf{NAVSIM.}
Tables~\ref{tab:v1} and~\ref{tab:v2} compare C2R
against recent end-to-end planners and driving VLAs.
C2R achieves the best results on both protocols:
\textbf{92.1 PDMS} on v1
and \textbf{90.4 EPDMS$^\dagger$}
(87.2 EPDMS) on v2.
The PDMS-trained policy also leads under EPDMS and
EPDMS$^\dagger$ (Appendix~\ref{app:metrics}).
Notably, C2R reaches these scores
with a 4B backbone and a single camera,
while all other top-performing
methods~\cite{sun2026drivefine,luo2026lastvla,%
li2025drivevlaw0,luo2026elfvla}
rely on 8B-class models
and/or multi-camera inputs.
On the same Qwen3-VL backbone,
Prefix Reasoning with direct LLM annotations
reaches only 86.5 PDMS (Table~\ref{tab:v1}).
The gain is consistent across sub-metrics,
with the main improvement on EP.

\noindent\textbf{NavHard.}
In Table~\ref{tab:navhard}, scorer-based methods are reported separately for fair comparison.
C2R sets a new state of the art
among non-scorer methods:
\textit{(i)}~\textbf{Among VLAs.}
Without extra data,
C2R reaches \textbf{34.0 EPDMS}
on \texttt{navtrain} alone,
outperforming all other VLAs
including Curious-VLA and DriveFine.
\textit{(ii)}~\textbf{Among all non-scorer methods.}
With SimScale~\cite{tian2026simscale} augmentation,
C2R reaches \textbf{42.8 EPDMS},
the first non-scorer result above 40
and surpassing RAP-DINO~\cite{feng2026rap3d}
despite using far less training data.
This also suggests that C2R benefits
from synthetic data scaling.
\textit{(iii)}~\textbf{With scorer integration.}
Paired with DrivoR~\cite{kirby2025drivor}
in a training-free setting,
C2R yields \textbf{49.6 EPDMS},
showing that its trajectories
retain quality under different evaluation.

\section{Understanding Coarse-to-Refine}
\label{sec:analysis}

\begin{figure}[t]
    \centering
    \begin{subfigure}[t]{0.49\linewidth}
        \centering
        \includegraphics[width=\linewidth]{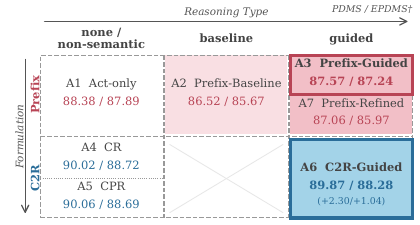}
        \caption{Output formulation and reasoning type.}
        \label{fig:formulation_overview_variants}
    \end{subfigure}
    \hfill
    \begin{subfigure}[t]{0.49\linewidth}
        \centering
        \includegraphics[width=\linewidth]{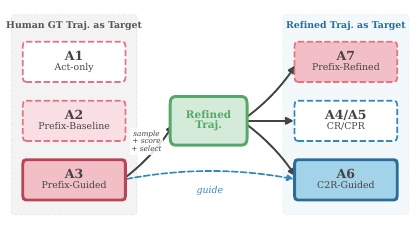}
        \caption{Supervision target source.}
        \label{fig:formulation_overview_targets}
    \end{subfigure}
    \caption{SFT ablations on output formulation,
    reasoning type, and target source.
    (a)~The grid reports PDMS (NAVSIM v1) /
    EPDMS$^\dagger$ (NAVSIM v2).
    Act-only directly uses the trajectory target
    without reasoning.
    Prefix-Baseline uses direct LLM labeling
    without rule guidance.
    Prefix-Guided uses the guided labeling step of GSRS
    under Prefix Reasoning.
    C2R-Guided uses the full C2R supervision:
    coarse trajectory, refinement reasoning,
    and refined trajectory target.
    CR removes reasoning from C2R,
    and CPR replaces reasoning with pause tokens.
    Prefix-Refined keeps Prefix Reasoning
    but regenerates guided annotations
    for the refined trajectory target.
    (b)~The target-source panel extends
    Prefix-Guided supervision to refined targets,
    yielding Prefix-Refined, CR/CPR, and C2R-Guided.}
    \label{fig:formulation_overview}
    \vspace{-12pt}
\end{figure}

C2R achieves VLA state-of-the-art performance
with a simple refinement formulation.
We analyze this result through two questions.
\emph{(i) What drives C2R's IL improvement?}
Section~\ref{sec:form_gain} shows
that the coarse-to-refine formulation itself
drives the IL gain,
even with semantically empty pause tokens;
the gain is consistent across base models
and not explained by target source alone.
This creates an apparent tension.
\emph{(ii) If explicit reasoning seems unnecessary for IL,
does C2R still utilize it for final prediction?}
Section~\ref{sec:functional} answers this through
activation intervention, image reliance, and attention analyses,
and shows RLVR needs explicit reasoning.
More refinement analyses are in Appendix~\ref{app:behavior}.

\subsection{Formulation-Driven Improvement}
\label{sec:form_gain}

\paragraph{Output Formulation, Reasoning Type, and Target Source.}
At the IL stage,
the ablation in Figure~\ref{fig:formulation_overview}
analyses three distinct dimensions: output formulation, reasoning type,
and target source.
Across matched settings, C2R consistently outperforms
Prefix Reasoning.
To isolate explicit reasoning,
we compare C2R with Coarse-Refine (CR), which removes reasoning,
and Coarse-Pause-Refine (CPR), which keeps the refinement formulation
but replaces reasoning with length-matched
pause tokens~\cite{goyal2024think}.
Their comparable scores
(88.72, 88.69, and 88.28 EPDMS$^\dagger$)
show that most IL gain comes from
the coarse-to-refine formulation,
not from reasoning semantics alone.
Figure~\ref{fig:formulation_overview}%
(\subref{fig:formulation_overview_targets})
further shows that, with the same synthesized refined targets,
C2R improves over Prefix Reasoning
from 85.97 to 88.28 EPDMS$^\dagger$,
so the gain is not simply due to better targets
(Appendix~\ref{app:sub_metrics}).

\paragraph{Coarse-Trajectory Source.}
Replacing human GT with trajectories generated by
$\pi_{\rm warmup}$ as the coarse trajectories during SFT
yields similar performance (Table~\ref{tab:coarse_source}(a)).
At inference, C2R improves its own coarse trajectories
while preserving the quality of human-GT coarse trajectories
provided through GT prefill (Table~\ref{tab:coarse_source}(b)).

\begin{table}[t]
\centering
\small
\caption{Coarse-trajectory source.
(a) In G2, we replace human GT with greedy trajectories from
$\pi_{\rm warmup}$ as $\tau^c$, keep the same refined
trajectories $\tau^f$, and re-annotate refinement reasoning
$R^{\rm ref}$ before repeating I2.
(b) We evaluate the same final RL model on NavTest under
standard inference and GT prefill. In GT prefill, the human-GT
trajectory is supplied as $\tau^c$ in the response prefix;
the model then generates $R^{\rm ref}$ and $\tau^f$.
$\Delta$ is refined PDMS minus coarse PDMS.
Details are in Appendix~\ref{app:behavior}.}
\label{tab:coarse_source}
\setlength{\tabcolsep}{3pt}
\begin{minipage}[t]{0.46\linewidth}
\centering
\textbf{(a) SFT}\\[3pt]
\begin{tabular}{@{}lrr@{}}
\toprule
Coarse source & PDMS $\uparrow$ & EPDMS$^\dagger$ $\uparrow$ \\
\midrule
Human GT & 89.87 & 88.28 \\
Generated by $\pi_{\rm warmup}$ & 89.83 & 88.07 \\
\bottomrule
\end{tabular}
\end{minipage}\hfill
\begin{minipage}[t]{0.52\linewidth}
\centering
\textbf{(b) Inference with GT prefill}\\[3pt]
\begin{tabular}{@{}lrrr@{}}
\toprule
Setting & \makecell{Coarse\\PDMS $\uparrow$} & \makecell{Refined\\PDMS $\uparrow$} & $\Delta$ \\
\midrule
Standard inference & 89.8 & 92.1 & +2.3 \\
GT prefill & 94.4 & 94.8 & +0.4 \\
\bottomrule
\end{tabular}
\end{minipage}
\end{table}

\begin{table}[t]
\centering
\small
\caption{Cross-backbone and RLVR ablations on NAVSIM v2.
\textbf{(a)}~Cross-backbone SFT comparison between C2R and Prefix Reasoning.
\textbf{(b)}~RLVR ablations start from
the corresponding SFT model;
\textemdash~denotes collapse to repeated pause tokens
with no valid trajectory.
Both panels report EPDMS$^\dagger$;
sub-metrics are in Appendix~\ref{app:sub_metrics}.}
\label{tab:formulation}
\setlength{\tabcolsep}{5pt}
\begin{minipage}[t]{0.45\textwidth}
\centering
\textbf{(a) Cross-Backbone (SFT)}\par\vspace{2pt}
\begin{tabular*}{\linewidth}{@{\extracolsep{\fill}}lcc}
\toprule
Backbone & Prefix & C2R \\
\midrule
Qwen3-VL-4B & 87.24 & \textbf{88.28} \\
Qwen3-VL-8B & 86.19 & \textbf{87.51} \\
InternVL3.5-8B & 85.04 & \textbf{87.70} \\
\bottomrule
\end{tabular*}
\end{minipage}%
\hfill
\begin{minipage}[t]{0.45\textwidth}
\centering
\textbf{(b) RLVR Ablation}\par\vspace{2pt}
\begin{tabular*}{\linewidth}{@{\extracolsep{\fill}}lr}
\toprule
Formulation & EPDMS$^\dagger$ \\
\midrule
\textcolor{gray}{C2R (Init after SFT)} & \textcolor{gray}{88.28} \\
Coarse-Pause-Refine & \textemdash \\
C2R + GRPO & 89.60 \\
C2R + SAPO & 89.69 \\
C2R + SWSAPO & \textbf{90.4} \\
\bottomrule
\end{tabular*}
\end{minipage}%
\vspace{-10pt}
\end{table}

\begin{figure}[t]
    \centering
    \includegraphics[width=\columnwidth]{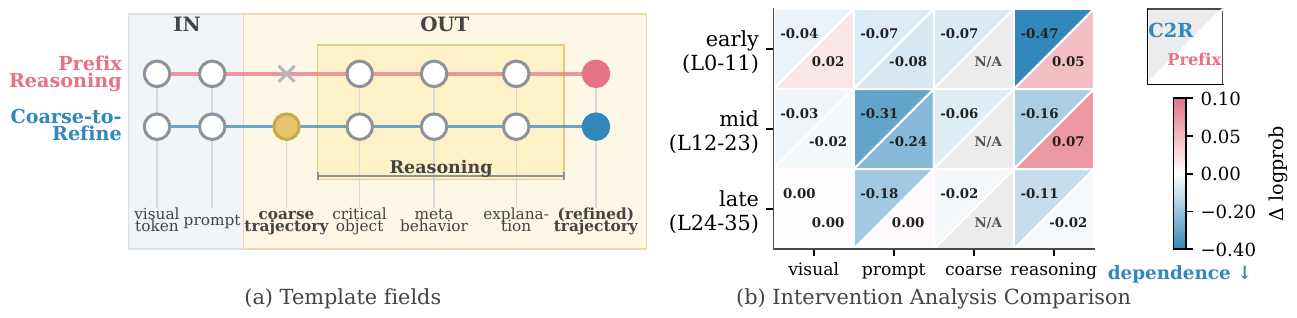}
    \vspace{-15pt}
    \caption{Activation intervention analysis.
    (a)~Field order before the final predicted trajectory.
    Prefix Reasoning generates reasoning before
    the trajectory;
    C2R inserts a coarse trajectory before reasoning
    and then predicts the refined trajectory.
    The reasoning field groups critical objects,
    meta behavior, and explanation.
    (b)~Intervention results.
    For each field and decoder-layer range,
    we zero hidden states under teacher forcing
    and report the change in the final trajectory's
    mean log-probability.
    Qwen3-VL-4B's 36 decoder layers are grouped into
    early L0\textendash11,
    middle L12\textendash23,
    and late L24\textendash35.
    C2R is shown in the upper-left triangle
    and Prefix Reasoning in the lower-right triangle;
    more negative values indicate stronger dependence
    on the intervened field.
    }
    \label{fig:p4}
    \vspace{-10pt}
\end{figure}

\paragraph{Cross-Backbone Consistency.}
C2R's improvement is consistent
across backbones:
it exceeds Prefix Reasoning by +1.04, +1.32, and +2.66
EPDMS$^\dagger$ on Qwen3-VL-4B, Qwen3-VL-8B,
and InternVL3.5-8B, respectively
(Table~\ref{tab:formulation}(a)).

\subsection{Functional Utilization of Reasoning}
\label{sec:functional}

The IL ablations 
reveal that explicit reasoning contributes marginally to performance
(Figure~\ref{fig:formulation_overview}),
raising a natural question:
does C2R utilize explicit reasoning
for final trajectory prediction?

\paragraph{Activation Intervention.}
Leveraging causal tracing~\cite{meng2022locating}, we intervene by zeroing hidden states of earlier fields
and measuring how final-trajectory prediction changes
(Figure~\ref{fig:p4}).
For C2R, intervening on refinement reasoning tokens
causes clear drops
across early, middle, and late layers
(by $-0.47$, $-0.16$, and $-0.11$, respectively).
The same intervention in Prefix Reasoning gives
positive deltas in early and middle layers
($+0.05$ and $+0.07$)
and remains near zero
in late layers ($-0.02$).
This indicates that C2R's trajectory prediction depends on
refinement reasoning, whereas Prefix Reasoning
doesn't show the same dependence.

\begin{figure}[t]
    \centering
    \includegraphics[width=\columnwidth]{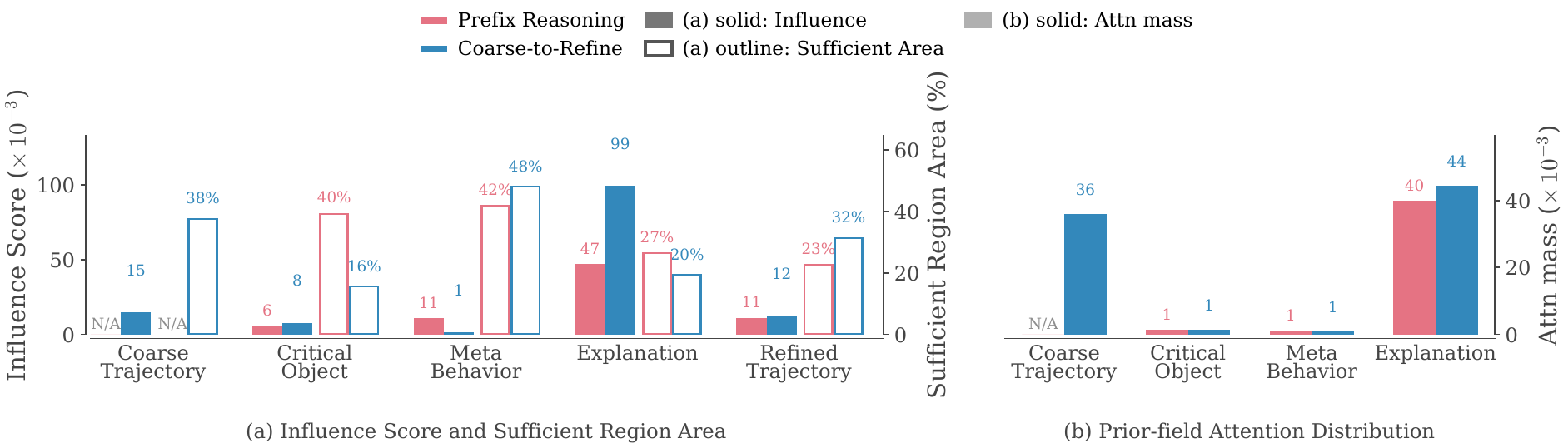}
    \vspace{-15pt}
    \caption{Field-level image reliance and prior-field attention.
    (a)~Image reliance of generated fields.
    Solid bars report the \textit{influence score}:
    the log-probability gap
    between the original image and a blank image.
    Larger values indicate stronger visual reliance.
    Outlines report \textit{sufficient region area}:
    the smallest visible area on a regular
    $4{\times}4$ grid
    that recovers 90\% of the full-image score
    under an insight-score-guided search.
    (b)~Attention to earlier generated fields.
    Bars report absolute decoder attention mass
    from final-trajectory tokens to earlier generated fields,
    averaged over late decoder layers and samples.
    Values are shown in $10^{-3}$ units
    and are not normalized across prior fields.
    In (a), C2R has a higher influence score
    on Explanation and a smaller sufficient-region area
    on Critical Object.
    In (b), C2R allocates visible attention mass
    to both Coarse Trajectory and Explanation.
    }
    \label{fig:p6}
    \vspace{-8pt}
\end{figure}

\begin{figure}[t]
    \centering
    \includegraphics[width=\columnwidth]{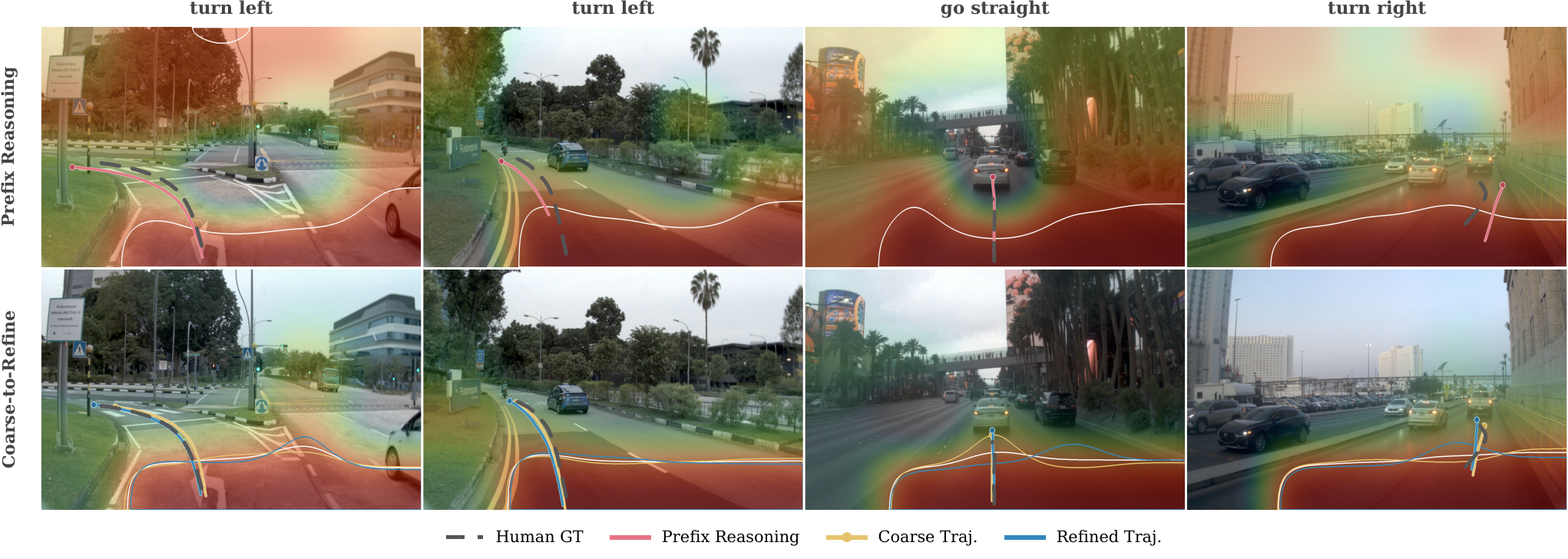}
    \vspace{-15pt}
    \caption{Sample visualizations for
    field-level image reliance.
    Each column shows a matched scene.
    Rows compare Prefix Reasoning and C2R.
    Trajectory overlays follow the legend below the figure.
    Heatmaps show field-level image-reliance maps.
    Additional samples are in
    Appendix~\ref{app:gallery}.}
    \label{fig:gallery}
    \vspace{-8pt}
\end{figure}

\paragraph{Field-Level Image Reliance.}
C2R's refinement explanation is more visually grounded.
We apply EAGLE-style image perturbations
to each generated field
(Figure~\ref{fig:p6}(a))~\cite{chen2026mllmsattendrelyon}.
The \textit{influence score}
compares log-probability under the original
and blank image
(\textit{``What They Rely On''}).
C2R's refinement explanation reaches roughly twice
Prefix Reasoning's score (0.099 vs.\ 0.047).
The \textit{sufficient region area} finds
the smallest visible region that recovers 90\%
of the full-image score
(\textit{``Where MLLMs Attend''}).
For critical-object identification,
C2R needs only 16\% visible area,
compared with 40\% for Prefix Reasoning.
Matched visualizations in Figure~\ref{fig:gallery}
show the same pattern.

\paragraph{Attention Allocation.}
We additionally investigate which earlier fields receive attention
during final-trajectory next-token prediction
(Figure~\ref{fig:p6}(b)).
For each earlier field, we aggregate decoder attention
from final-trajectory tokens to its tokens,
and average over late layers and samples.
C2R nearly doubles the total attention
to earlier fields relative to Prefix Reasoning
(0.083 vs.\ 0.042).
The increase is due to a newly introduced attention path
to the coarse trajectory
(0.036),
while attention to the explanation remains slightly higher
than in Prefix Reasoning (0.044 vs.\ 0.040).
Thus, C2R  incorporates both the coarse draft and explanation
when predicting the final trajectory.

\paragraph{RLVR Relies on Explicit Reasoning.}
Finally, Table~\ref{tab:formulation}(b)
investigates whether RLVR continues to yield improvements
when reasoning is replaced by
semantically empty pause tokens.
RLVR on CPR collapses to repeated pause tokens
and produces no valid trajectory,
showing that pause tokens do not provide
usable tokens for RLVR optimization.
C2R instead improves across RLVR variants
and reaches 90.4 EPDMS$^\dagger$ with SWSAPO.
Together with the IL ablations,
this separates the two roles:
the refinement formulation accounts for most IL gain,
whereas RLVR needs usable reasoning tokens. \space

\section{Conclusion and Limitations}
\label{sec:conclusion}

We have presented Coarse-to-Refine (C2R),
an autoregressive self-refinement formulation for driving VLA
that first drafts a coarse trajectory,
uses explicit reasoning to assess the draft,
and then outputs the refined trajectory.
Controlled variants confirm
that the C2R formulation drives IL improvement
through refinement,
mechanistic analyses verify
that reasoning is functionally utilized
in refined trajectory prediction,
and explicit reasoning tokens are necessary
for RLVR to improve trajectory quality.
C2R achieves VLA state-of-the-art performance:
92.1 PDMS on NAVSIM v1,
90.4 EPDMS$^\dagger$ on NAVSIM v2,
and 49.6 EPDMS on NavHard.
The current data construction employs
rule-based scoring
to synthesize refined trajectory targets, while incorporating learnable scorers for this step is left for future work.

\section*{Acknowledge}
This work is funded by the National Natural Science Foundation of China under Grant No. 62576018 and No. 62550184, the
Beijing Natural Science Foundation under Grant No. L244043 and
L2607011, the Zhejiang Provincial Natural Science Foundation
of China under Grant No. LD24F020007, DiDi and Wuxi Research Institute of Applied Technologies, Tsinghua University under Grant 20242001120.

\bibliographystyle{plainnat}
\bibliography{references}

\newpage

\appendix

\section{LLM Usage Declaration}
\label{app:llm_usage}

Qwen3-VL-235B is used as a core component
of the Guided Self-Refinement Synthesis (GSRS) pipeline
(Section~\ref{sec:il}).
It annotates chain-of-thought reasoning fields
--- critical objects, meta behaviour,
action explanation, and refinement explanation ---
for constructing supervised fine-tuning data
on the training split.
This annotation is performed offline
on training samples only;
no large language model is invoked at inference time.
Beyond data synthesis,
LLMs were used to assist with paper writing and editing.

\section{Guided Self-Refinement Synthesis Details}
\label{app:gsrs}

\begin{figure}[H]
    \centering
    \includegraphics[width=\linewidth]{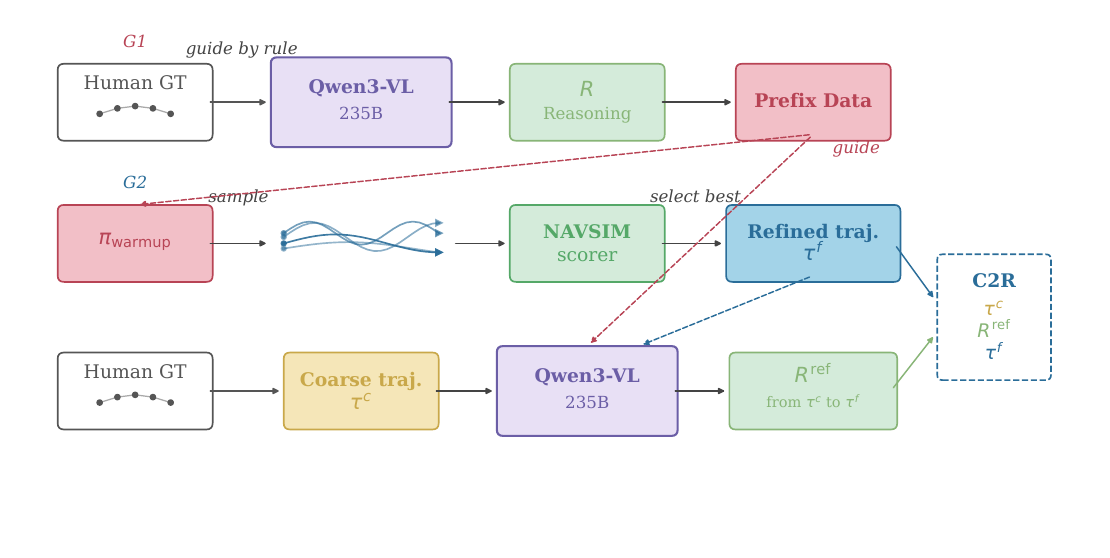}
    \vspace{-6pt}
    \caption{Detailed GSRS data construction.
    In G1, rule guidance is provided to Qwen3-VL-235B,
    which annotates Prefix reasoning from human GT trajectories
    to form Prefix Data.
    In G2, the warmup policy $\pi_{\rm warmup}$
    samples trajectory candidates,
    the NAVSIM scorer selects the refined trajectory $\tau^f$,
    and the human GT trajectory is used as the coarse trajectory
    $\tau^c$.
    Prefix Data guides Qwen3-VL-235B again
    to label refinement reasoning $R^{\rm ref}$
    from $\tau^c$ to $\tau^f$,
    producing C2R supervision
    $(\tau^c, R^{\rm ref}, \tau^f)$.}
    \label{fig:gsrs_g1g2}
\end{figure}

GSRS builds the C2R supervision that is not directly available in
standard trajectory annotations.
As summarized in Figure~\ref{fig:gsrs_g1g2},
GSRS has two data-construction stages:
\textbf{G1: Prefix Annotation}
builds Prefix Data from human trajectory annotations,
and \textbf{G2: C2R Synthesis}
turns warmup-policy candidates into
$(\tau^c, R^{\rm ref}, \tau^f)$ supervision.
The two SFT passes use these data products:
Warmup SFT learns $\pi_{\rm warmup}$ from Prefix Data,
and C2R SFT trains the final C2R response format.

\subsection{GSRS Procedure and Label Fields}

\paragraph{G1: Prefix Annotation.}
For each \texttt{navtrain} scene, G1 starts from rule-based
proposals and asks Qwen3-VL-235B to correct them using the
front-view image, high-level command, 1.5-second ego history, and human
trajectory target.  The rules are intentionally simple: speed is
estimated from trajectory velocity change, command is mapped from the
navigation command, and critical-object labels are treated as visual
proposals to be verified by the VLM.
Specifically, the speed proposal uses $v_{\rm end}-v_{\rm start}$
from the human trajectory, and the command proposal is mapped from
NAVSIM's ground-truth \texttt{ego\_status.driving\_command}.
The rules are used only for offline annotation and are fixed before
training, without tuning on validation or test results.

Under the same Prefix formulation and human-trajectory target,
rule-guided labeling improves both PDMS and EPDMS$^\dagger$
over direct labeling
(Table~\ref{tab:formulation_sub_metrics}).
The VLM revises rather than directly copies the proposals:
the keep-speed share changes from 64.64\% in rule proposals to
48.86\% in G1 outputs and 48.14\% in the final C2R data
(Table~\ref{tab:gsrs_data_stats}).

The resulting Prefix Reasoning annotation contains three fields:
\texttt{critical\_objects}, \texttt{meta\_behaviour}, and
\texttt{explanation}.  The \texttt{critical\_objects} field audits
twelve object or condition classes, including vehicles, pedestrians,
cyclists, construction, traffic elements, road hazards, and special
cases such as emergency or door-opening vehicles.
The \texttt{meta\_behaviour} field assigns one speed label
(\texttt{keep}, \texttt{accelerate}, or \texttt{decelerate}) and one
command label
(\texttt{straight}, \texttt{yield}, \texttt{left\_turn},
\texttt{right\_turn}, \texttt{lane\_follow},
\texttt{lane\_change\_left}, \texttt{lane\_change\_right},
or \texttt{reverse}).  The explanation then gives the driving rationale
behind the trajectory target.

\paragraph{G2: C2R Synthesis.}
After Warmup SFT trains $\pi_{\rm warmup}$ on Prefix Data,
G2 samples trajectory candidates from $\pi_{\rm warmup}$ on the
training split, scores them with the NAVSIM scorer, and selects the
best candidate as the refined trajectory $\tau^f$.  The human
trajectory is used as the coarse trajectory $\tau^c$.  Here ``coarse''
denotes its position as the first trajectory in the C2R response.
Using the human trajectory keeps the coarse field tied to the same
trajectory target used in warmup training, rather than using a sampled
candidate as $\tau^c$.

Qwen3-VL-235B then labels the refinement reasoning $R^{\rm ref}$ from
$\tau^c$ to $\tau^f$.  This annotation is also guided: the Prefix
Data from G1 provide proposals for
\texttt{critical\_objects} and \texttt{meta\_behaviour}, and the VLM
checks or revises them according to the image and the
coarse-to-refined trajectory change.

\paragraph{Refined-Trajectory Quality.}
Table~\ref{tab:selected_target_quality} compares the PDMS
of human GT and the refined trajectories $\tau^f$ selected
in G2 on the same scenes from the GSRS training split.
The refined trajectories have higher mean and median PDMS,
with a larger proportion scoring at least 95.

\begin{table}[H]
\centering
\small
\caption{PDMS distributions of human GT and the refined
trajectories $\tau^f$ selected in G2.
Trajectories are paired by scene token on the GSRS training split.
PDMS is reported on a 0--100 scale; the last column gives
the percentage of trajectories with PDMS at least 95.}
\label{tab:selected_target_quality}
\begin{tabular}{@{}lrrrr@{}}
\toprule
Trajectory & Mean PDMS & Median PDMS & 10th percentile & PDMS $\geq 95$ (\%) \\
\midrule
Human GT & 94.10 & 95.94 & 85.71 & 54.58 \\
Refined trajectory $\tau^f$ & 96.41 & 98.47 & 91.34 & 87.99 \\
\bottomrule
\end{tabular}
\end{table}

\subsection{C2R Labeling Prompt}

\begin{figure}[H]
    \centering
    \begin{tcolorbox}[
        title=\textbf{Prompt and Example for C2R Refinement Labeling},
        enhanced,
        fontupper=\footnotesize,
        colback=white,
        colframe=black!45,
        boxsep=3pt,
        left=4pt,
        right=4pt,
        top=3pt,
        bottom=3pt
    ]
    \begin{minipage}[t]{0.55\linewidth}
    \vspace{0pt}
    \textbf{Question.}

    You are an expert autonomous driver.  Given a front-view image,
    high-level intent, past ego trajectory, a \textbf{Coarse
    Trajectory}, a \textbf{Refined Trajectory}, and reference proposals,
    generate the reasoning that bridges the coarse trajectory to the
    refined trajectory.

    \medskip
    \textbf{Labeling instructions.}
    \begin{enumerate}
        \item Identify critical objects or conditions that justify the
        trajectory change.
        \item Label the behavior of the refined trajectory with one
        speed category and one command category.
        \item Explain the change by contrasting the coarse motion, the
        visual evidence, and the refined motion.
    \end{enumerate}

    \textbf{Reference proposals.}

    The provided \texttt{critical\_objects} and
    \texttt{meta\_behaviour} fields are proposals from Prefix Reasoning.
    Check and correct them; do not copy them blindly.

    \medskip
    \textbf{Output format.}

    Return strict JSON with exactly three fields:
    \texttt{critical\_objects}, \texttt{meta\_behaviour}, and
    \texttt{explanation}.
    \end{minipage}
    \hfill
    \begin{minipage}[t]{0.41\linewidth}
    \vspace{0pt}
    \centering
    \includegraphics[width=\linewidth]{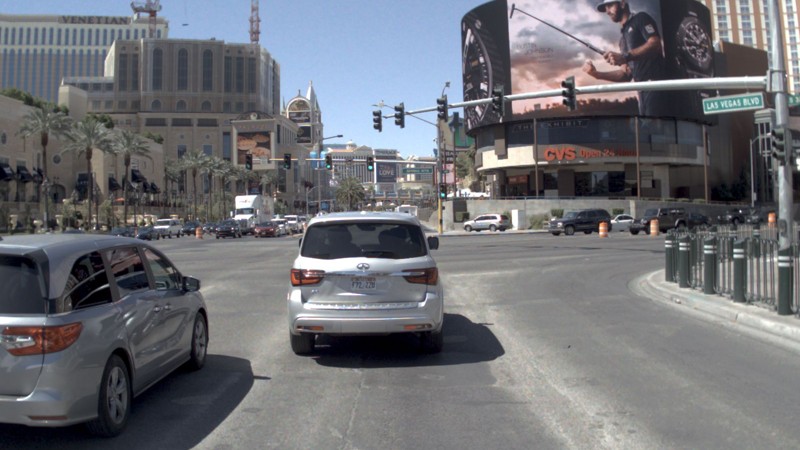}

    \raggedright
    \medskip
    \textbf{Example input snippet.}

    Intent: go straight. \\
    Coarse endpoint: $(7.81,0.05,0.00)$. \\
    Refined endpoint: $(8.49,0.06,0.01)$. \\
    Full trajectory pair: eight raw-scale ego-frame waypoints.

    \medskip
    \textbf{Example output snippet.}

    \texttt{critical\_objects}: nearby vehicle = yes,
    traffic element = yes. \\
    \texttt{meta\_behaviour}: speed = accelerate,
    command = straight. \\
    \texttt{explanation}: the coarse plan is conservative, while the
    visible vehicle ahead and green traffic signal support smooth
    forward acceleration within the lane.
    \end{minipage}
    \end{tcolorbox}
    \caption{C2R refinement labeling prompt and example.
    The example uses raw-scale ego-frame coordinates from the same
    scene used in Figure~\ref{fig:gsrs_examples}.}
    \label{fig:refine_labeling_prompt}
\end{figure}

Figure~\ref{fig:refine_labeling_prompt} reports the C2R refinement
labeling prompt.  The prompt, image, trajectory pair, reference
proposals, and example output are kept in one box because the
annotation task is to explain a specific trajectory change using the
visible scene.

\subsection{Data Sources and Statistics}

Table~\ref{tab:gsrs_data_stats} summarizes the data variants used by
GSRS and its ablations.  The final C2R training data are
\texttt{C2R-Guided-by-Prefix}, whose refined trajectory targets are
selected from warmup-policy candidates and whose reasoning fields are
guided by G1 Prefix Data.  In this
set, the most frequent positive critical-object labels are
\texttt{traffic\_element} (86.06\%),
\texttt{nearby\_vehicle} (82.73\%), and
\texttt{conflicting\_vehicle} (65.29\%).  The main command labels are
\texttt{straight} (46.92\%), \texttt{left\_turn} (20.53\%),
\texttt{lane\_follow} (20.27\%), and \texttt{right\_turn} (11.76\%).

\begin{table}[H]
\centering
\footnotesize
\setlength{\tabcolsep}{3.5pt}
\caption{GSRS data variants.  Target is \texttt{human} for human
trajectory targets and \texttt{refined} for scorer-selected refined
trajectory targets.  Speed labels are reported in separate columns.}
\label{tab:gsrs_data_stats}
\begin{tabular}{@{}lllccc@{}}
\toprule
Dataset & Role & Target & Keep & Accel. & Decel. \\
\midrule
Prefix-Baseline & direct labels & human & 15.11 & 41.58 & 43.31 \\
Rule proposals & heuristic seed & human & 64.64 & 16.91 & 18.46 \\
Prefix-Guided & G1 output & human & 48.86 & 30.27 & 20.87 \\
C2R-Guided-by-Rule & ablation & refined & 63.29 & 17.35 & 19.36 \\
\textbf{C2R-Guided-by-Prefix} & \textbf{final C2R} &
\textbf{refined} & \textbf{48.14} &
\textbf{30.29} & \textbf{21.57} \\
\bottomrule
\end{tabular}
\end{table}

\subsection{Response-Format Examples}

\begin{figure}[H]
    \centering
    \begin{tcolorbox}[
        title=\textbf{Raw-Scale Response Examples on the Same Scene},
        enhanced,
        fontupper=\scriptsize,
        colback=white,
        colframe=black!45,
        boxsep=3pt,
        left=4pt,
        right=4pt,
        top=3pt,
        bottom=3pt
    ]
    \begin{center}
    \includegraphics[width=0.62\linewidth]{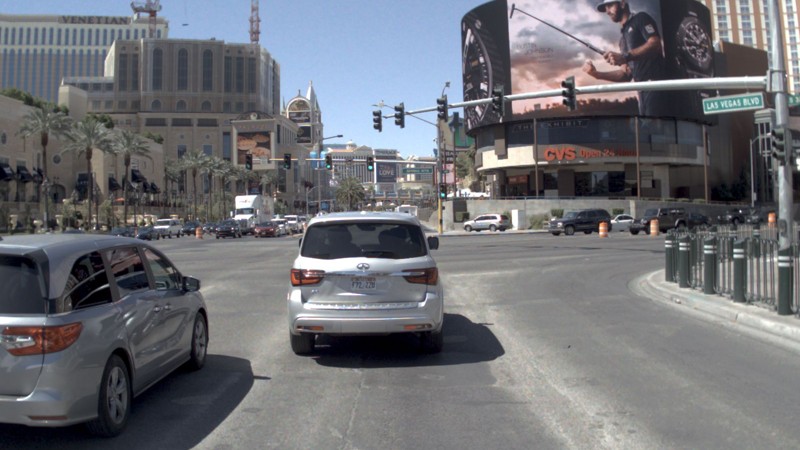}
    \end{center}

    \begin{minipage}[t]{0.48\linewidth}
    \vspace{0pt}
    \textbf{Prefix Reasoning response.}

    \textbf{Response fields:}
    critical objects $\rightarrow$ meta behaviour $\rightarrow$
    explanation $\rightarrow$ future trajectory.

    \textbf{Snippet:}
    \texttt{critical\_objects}: nearby vehicle = yes,
    traffic element = yes. \\
    \texttt{meta\_behaviour}: speed = accelerate,
    command = straight. \\
    \texttt{explanation}: the ego vehicle accelerates straight ahead
    because nearby vehicles maintain lane position and the traffic
    signal permits forward movement.
    \[
    \begin{aligned}
    \tau = [&(0.00,0.00,0.00), (0.03,0.00,0.00),\\
            &(0.30,0.00,0.00), (1.01,0.00,0.00),\\
            &(2.15,0.00,0.00), (3.67,0.02,0.00),\\
            &(5.57,0.03,0.00), (7.81,0.05,0.00)] .
    \end{aligned}
    \]
    \end{minipage}
    \hfill
    \begin{minipage}[t]{0.48\linewidth}
    \vspace{0pt}
    \textbf{C2R response.}

    \textbf{Response fields:}
    coarse trajectory $\rightarrow$ critical objects $\rightarrow$
    meta behaviour $\rightarrow$ explanation $\rightarrow$
    refined trajectory.

    \textbf{Snippet:}
    \[
    \begin{aligned}
    \tau^c = [&(0.00,0.00,0.00), (0.03,0.00,0.00),\\
              &(0.30,0.00,0.00), (1.01,0.00,0.00),\\
              &(2.15,0.00,0.00), (3.67,0.02,0.00),\\
              &(5.57,0.03,0.00), (7.81,0.05,0.00)] .
    \end{aligned}
    \]
    \texttt{critical\_objects}: nearby vehicle = yes,
    traffic element = yes. \\
    \texttt{meta\_behaviour}: speed = accelerate,
    command = straight. \\
    \texttt{explanation}: the coarse plan is conservative; the refined
    plan moves farther forward while staying in lane, matching the
    visible vehicle and traffic signal.
    \[
    \begin{aligned}
    \tau^f = [&(0.00,0.00,0.00), (0.13,0.00,0.00),\\
              &(0.50,0.00,0.00), (1.24,0.01,0.00),\\
              &(2.43,0.01,0.00), (3.99,0.01,0.01),\\
              &(6.03,0.02,0.01), (8.49,0.06,0.01)] .
    \end{aligned}
    \]
    \end{minipage}
    \end{tcolorbox}
    \caption{Raw-scale examples of Prefix Reasoning and C2R response
    formats.  The two snippets use the same scene and are shortened only
    in the natural-language fields; all eight displayed waypoints are
    kept.}
    \label{fig:gsrs_examples}
\end{figure}

Figure~\ref{fig:gsrs_examples} shows raw-scale response snippets from
one training scene.  Prefix Reasoning emits reasoning fields before the
future trajectory.  C2R emits the coarse trajectory, then the
refinement reasoning, and finally the refined trajectory.  The
trajectory values are copied from raw-scale sample files and shown as
plain field values.

\section{Metric Definitions}
\label{app:metrics}

We evaluate on the NAVSIM benchmark~\cite{dauner2024navsim}
using the PDM Score (PDMS) for v1
and the Extended PDM Score (EPDMS) for v2~\cite{cao2025pseudo}.

\paragraph{PDMS (PDM Score).}
PDMS is the composite planning metric of NAVSIM v1,
consisting of five sub-metrics
divided into penalty terms
and weighted-average terms.
No at-fault Collision (NC) and
Drivable Area Compliance (DAC)
are penalty terms that enter multiplicatively;
Time-to-Collision (TTC),
Ego Progress (EP),
and Comfort (C) form the weighted average:
\begin{equation}
\text{PDMS}
= \text{NC} \cdot \text{DAC} \cdot
  \frac{
    5 \cdot \text{TTC}
    + 5 \cdot \text{EP}
    + 2 \cdot \text{C}
  }{12}.
\end{equation}

\paragraph{EPDMS (Extended PDM Score).}
EPDMS is introduced in NAVSIM v2~\cite{cao2025pseudo},
extending PDMS from 5 to 9 sub-metrics.
It adds two penalty terms ---
Driving Direction Compliance (DDC)
and Traffic Light Compliance (TLC) ---
and extends the weighted-average component
with Lane Keeping (LK),
History Comfort (HC),
and Extended Comfort (EC),
while replacing the original Comfort:
\begin{equation}
\text{EPDMS}
= \text{NC} \cdot \text{DAC}
  \cdot \text{DDC} \cdot \text{TLC}
  \cdot
  \frac{
    5 \cdot \text{EP}
    + 5 \cdot \text{TTC}
    + 2 \cdot \text{LK}
    + 2 \cdot \text{HC}
    + 2 \cdot \text{EC}
  }{16}.
\end{equation}
All sub-metrics are false-positive-filtered:
a violation is not penalized
when the human driver also violates the same rule
in the logged scenario.

EPDMS also uses a different normalization for ego progress,
while History Comfort evaluates smoothness across the
history--prediction trajectory.

\paragraph{EPDMS$^\dagger$ (Bug-fixed Metric).}
After the initial release of NAVSIM v2,
the authors identified and fixed a bug in the
downstream aggregation used for EPDMS reporting.
EPDMS$^\dagger$ denotes the bug-fixed EPDMS metric
released by the NAVSIM v2 authors.
We report both the original EPDMS and the
bug-fixed EPDMS$^\dagger$
in the main comparison (Table~\ref{tab:v2}),
and use EPDMS$^\dagger$ exclusively
in all ablation studies (Section~\ref{sec:analysis}).

\paragraph{NavHard.}
NavHard~\cite{cao2025pseudo} is a two-stage
pseudo-closed-loop benchmark
for safety-critical scenarios.
Stage~1 evaluates planning on real observations
while background vehicles react
via the Intelligent Driver Model (IDM),
producing an EPDMS score $s_1$.
Stage~2 perturbs the ego pose
and renders synthetic observations,
testing robustness under distribution shift.
Each initial scene yields
multiple follow-up evaluations;
their EPDMS scores
are aggregated into $s_2$
via Gaussian-weighted average:
\begin{equation}
s_2
= \sum_i \hat{w}^{\,i} \, s_2^{\,i},
\qquad
\hat{w}^{\,i}
= \frac{w^i}{\sum_j w^j},
\qquad
w^i
= \exp\!\Bigl(
  -\frac{\lVert x^i - \hat{x} \rVert^2}
        {2\sigma^2}
\Bigr),
\end{equation}
where $x^i$ is the perturbed ego state,
$\hat{x}$ the original logged state,
and $\sigma^2 = 0.1$ by default.
The combined score for each initial scene
is $s_{\text{combined}} = s_1 \cdot s_2$;
the final NavHard metric
averages $s_{\text{combined}}$
over all initial scenes
in the evaluation set.

\section{Implementation Details}
\label{app:impl}

We summarize the implementation settings
used for the reported C2R experiments.
C2R is built on Qwen3-VL-4B
and uses a single front-view camera image,
the high-level navigation command,
and ego-state context as input.
The future trajectory covers four seconds at 2\,Hz,
giving eight ego-frame waypoints.
During training and inference,
waypoints are serialized as ordinary text tokens,
and NAVSIM scores are computed
from the parsed final trajectory.

\begin{table}[H]
\centering
\footnotesize
\setlength{\tabcolsep}{4pt}
\caption{Model and input configuration.}
\label{tab:impl_model}
\begin{tabular}{>{\raggedright\arraybackslash}p{0.30\linewidth}
                >{\raggedright\arraybackslash}p{0.60\linewidth}}
\toprule
Setting & Value \\
\midrule
Backbone & Qwen3-VL-4B \\
Camera input & single front-view camera \\
Driving context & navigation command, ego state, and 1.5\,s ego history \\
Trajectory horizon & 4\,s, 2\,Hz, 8 waypoints \\
Waypoint format & text-serialized ego-frame waypoints \\
Trajectory to evaluate & refined trajectory $\tau^f$ only \\
\bottomrule
\end{tabular}
\end{table}

\paragraph{Supervised Fine-tuning.}
The IL implementation follows the
G1/I1/G2/I2 pipeline
described in Section~\ref{sec:il}.
\textbf{G1: Prefix Annotation} produces Prefix Data
for \textbf{I1: Warmup SFT}.
\textbf{G2: C2R Synthesis} then produces
$(\tau^c,R^{\rm ref},\tau^f)$ supervision
for \textbf{I2: C2R SFT},
which initializes from the I1 warmup checkpoint.
Both SFT passes update all model modules
in the reported setting.
Table~\ref{tab:impl_sft} reports the shared
and pass-specific hyperparameters.

\begin{table}[H]
\centering
\footnotesize
\setlength{\tabcolsep}{3pt}
\caption{SFT hyperparameters.}
\label{tab:impl_sft}
\begin{tabular}{>{\raggedright\arraybackslash}p{0.22\linewidth}
                >{\raggedright\arraybackslash}p{0.33\linewidth}
                >{\raggedright\arraybackslash}p{0.33\linewidth}}
\toprule
Setting & I1: Warmup SFT & I2: C2R SFT \\
\midrule
Supervision source & G1 Prefix Data, ${\sim}$103K navtrain &
G2 C2R supervision, ${\sim}$103K navtrain \\
Response format & $R,\tau$ & $\tau^c,R^{\rm ref},\tau^f$ \\
Initialization & Qwen3-VL-4B & I1 warmup checkpoint \\
Trainable modules & all modules & all modules \\
Epochs & 3 & 3 \\
Effective global batch size & 32 & 32 \\
Learning rate & $4.0{\times}10^{-5}$ & $4.0{\times}10^{-5}$ \\
Precision & bfloat16 & bfloat16 \\
\bottomrule
\end{tabular}
\end{table}

\paragraph{RLVR and SWSAPO.}
RLVR initializes from the I2 C2R SFT checkpoint
and optimizes only the parsed refined trajectory $\tau^f$
with the NAVSIM verified reward.
Invalid or unparsable responses receive zero reward.
We use group-relative advantage estimation,
SAPO-style soft gating,
and segment weights so that tokens closer
to the rewarded final trajectory
receive larger update weights.

\begin{table}[H]
\centering
\footnotesize
\setlength{\tabcolsep}{4pt}
\caption{RLVR/SWSAPO hyperparameters for the reported C2R model.}
\label{tab:impl_rl}
\begin{tabular}{>{\raggedright\arraybackslash}p{0.39\linewidth}
                >{\raggedright\arraybackslash}p{0.51\linewidth}}
\toprule
Setting & Value \\
\midrule
Initial policy & I2 C2R SFT checkpoint \\
Reward target & parsed refined trajectory $\tau^f$ \\
Reward metric & NAVSIM PDMS \\
Actor learning rate & $1.0{\times}10^{-6}$ \\
Segment weights $(w_c,w_r,w_f)$ & 0.25 / 0.70 / 1.60 \\
Precision & bfloat16 \\
\bottomrule
\end{tabular}
\end{table}

\paragraph{ADAS Exploration.}
Adaptive Diversity-Aware Sampling is used only
to choose informative RL training scenes.
For each ADAS round,
we sample repeated trajectories from the current policy
on training scenes,
score the rollouts with the NAVSIM scorer,
compute per-scene reward statistics,
and retain scenes whose rollout group
has non-trivial score variance and mixed outcomes.
These filtered scene identifiers are passed to the RL dataloader;
ADAS does not introduce new labels
or change the reward definition,
and it does not add an external planner.

\paragraph{Inference and Compute.}
At inference time,
the model generates a single C2R response
and the planner uses only the parsed $\tau^f$.
No external planner and no multi-turn refinement loop are used.
Repeated rollouts are used for training-scene filtering
or separate analysis,
not as an additional refinement loop
in the C2R policy itself.
We report latency and throughput comparisons
separately in the efficiency analysis.

\begin{table}[H]
\centering
\footnotesize
\setlength{\tabcolsep}{4pt}
\caption{Compute settings.}
\label{tab:impl_compute}
\begin{tabular}{>{\raggedright\arraybackslash}p{0.36\linewidth}
                >{\raggedright\arraybackslash}p{0.54\linewidth}}
\toprule
Setting & Value \\
\midrule
Training hardware & one 8$\times$H100 GPU node \\
Training compute & SFT: about 62 H100-hours; RLVR: about 144 H100-hours \\
\bottomrule
\end{tabular}
\end{table}

\section{Formulation Sub-metric Results}
\label{app:sub_metrics}

Tables~\ref{tab:formulation_sub_metrics}--\ref{tab:formulation_rlvr_sub_metrics}
report the NAVSIM v2 breakdown for the formulation ablations
summarized in the main formulation figure and table.  The sub-metric
columns follow the NAVSIM v2 definitions, and EPDMS$^\dagger$
uses the bug-fixed EPDMS metric that corrects the downstream
aggregation used for EPDMS reporting.
For the SFT formulation variants, the rightmost
column additionally reports the final PDMS from a NAVSIM v1 evaluation.

The dash in the pause-token RLVR row denotes the collapsed run that
produces no valid trajectory.

\begin{table}[H]
\centering
\footnotesize
\setlength{\tabcolsep}{3pt}
\caption{SFT formulation breakdown on NAVSIM v2.
NC: No at-fault Collision,
DAC: Drivable Area Compliance,
DDC: Driving Direction Compliance,
TLC: Traffic Light Compliance,
EP: Ego Progress,
TTC: Time-to-Collision,
LK: Lane Keeping,
HC: History Comfort,
and EC: Extended Comfort.
NC through EC are NAVSIM v2 sub-metrics.
EPDMS$^\dagger$ is the bug-fixed EPDMS metric that corrects the
downstream aggregation used for EPDMS reporting.
The rightmost PDMS column reports the final score from an additional
NAVSIM v1 evaluation.
All values are percentages rounded to one decimal place.}
\label{tab:formulation_sub_metrics}
\resizebox{\textwidth}{!}{%
\begin{tabular}{@{}llcccccccccc@{\hskip 5pt\vrule width 0.8pt\hskip 5pt}c@{}}
\toprule
Backbone & Variant
& NC$\uparrow$ & DAC$\uparrow$ & DDC$\uparrow$ & TLC$\uparrow$
& EP$\uparrow$ & TTC$\uparrow$ & LK$\uparrow$ & HC$\uparrow$
& EC$\uparrow$ & EPDMS$^\dagger$\,$\uparrow$ & PDMS$\uparrow$ \\
\midrule
Qwen3-VL-4B & A1 Act-only
& 98.3 & 96.6 & 99.5 & 99.8 & 87.1 & 97.7 & 97.7 & 98.3 & 79.3 & 87.9 & 88.4 \\
Qwen3-VL-4B & A2 Prefix-Baseline
& 97.8 & 95.1 & 99.3 & 99.8 & 87.0 & 97.3 & 97.1 & 98.3 & 76.0 & 85.7 & 86.5 \\
Qwen3-VL-4B & A3 Prefix-Guided
& 98.3 & 95.7 & 99.4 & 99.9 & 87.1 & 97.5 & 97.0 & 98.3 & 83.2 & 87.2 & 87.6 \\
Qwen3-VL-4B & A4 Coarse-Refine (CR)
& 97.4 & 96.8 & 99.1 & 99.7 & 93.0 & 96.6 & 97.3 & 98.1 & 80.6 & 88.7 & 90.0 \\
Qwen3-VL-4B & A5 Coarse-Pause-Refine (CPR)
& 97.2 & 96.8 & 99.1 & 99.7 & 93.2 & 96.5 & 97.3 & 98.1 & 81.3 & 88.7 & 90.1 \\
Qwen3-VL-4B & A6 C2R-Guided
& 97.3 & 96.2 & 99.0 & 99.8 & 93.1 & 96.6 & 96.7 & 98.1 & 79.3 & 88.3 & 89.9 \\
Qwen3-VL-4B & A7 Prefix-Refined
& 96.9 & 95.1 & 98.7 & 99.7 & 92.9 & 96.0 & 96.3 & 98.1 & 75.4 & 86.0 & 87.1 \\
\bottomrule
\end{tabular}}
\end{table}

\begin{table}[H]
\centering
\footnotesize
\setlength{\tabcolsep}{3pt}
\caption{Cross-backbone SFT breakdown on NAVSIM v2.
NC through EC are NAVSIM v2 sub-metrics.
EPDMS$^\dagger$ is the bug-fixed EPDMS metric that corrects the
downstream aggregation used for EPDMS reporting.
All values are percentages rounded to one decimal place.}
\label{tab:formulation_backbone_sub_metrics}
\resizebox{\textwidth}{!}{%
\begin{tabular}{@{}llcccccccccc@{}}
\toprule
Backbone & Variant
& NC$\uparrow$ & DAC$\uparrow$ & DDC$\uparrow$ & TLC$\uparrow$
& EP$\uparrow$ & TTC$\uparrow$ & LK$\uparrow$ & HC$\uparrow$
& EC$\uparrow$ & EPDMS$^\dagger$\,$\uparrow$ \\
\midrule
Qwen3-VL-4B & Prefix Reasoning
& 98.3 & 95.7 & 99.4 & 99.9 & 87.1 & 97.5 & 97.0 & 98.3 & 83.2 & 87.2 \\
Qwen3-VL-4B & C2R
& 97.3 & 96.2 & 99.0 & 99.8 & 93.1 & 96.6 & 96.7 & 98.1 & 79.3 & 88.3 \\
Qwen3-VL-8B & Prefix Reasoning
& 97.9 & 95.2 & 99.3 & 99.9 & 87.1 & 97.2 & 96.9 & 98.3 & 81.4 & 86.2 \\
Qwen3-VL-8B & C2R
& 96.8 & 96.2 & 99.0 & 99.7 & 93.1 & 96.0 & 96.9 & 98.1 & 79.2 & 87.5 \\
InternVL3.5-8B & Prefix Reasoning
& 98.2 & 94.1 & 99.0 & 99.9 & 85.9 & 97.6 & 96.2 & 98.4 & 80.6 & 85.0 \\
InternVL3.5-8B & C2R
& 96.9 & 96.3 & 99.0 & 99.7 & 93.3 & 96.1 & 97.0 & 98.1 & 80.6 & 87.7 \\
\bottomrule
\end{tabular}}
\end{table}

\begin{table}[H]
\centering
\footnotesize
\setlength{\tabcolsep}{3pt}
\caption{RLVR breakdown on NAVSIM v2.
NC through EC are NAVSIM v2 sub-metrics.
EPDMS$^\dagger$ is the bug-fixed EPDMS metric that corrects the
downstream aggregation used for EPDMS reporting.
\textemdash{} denotes the collapsed pause-token run with no valid
trajectory.
All values are percentages rounded to one decimal place.}
\label{tab:formulation_rlvr_sub_metrics}
\resizebox{\textwidth}{!}{%
\begin{tabular}{@{}lllcccccccccc@{}}
\toprule
Backbone & Variant & Training
& NC$\uparrow$ & DAC$\uparrow$ & DDC$\uparrow$ & TLC$\uparrow$
& EP$\uparrow$ & TTC$\uparrow$ & LK$\uparrow$ & HC$\uparrow$
& EC$\uparrow$ & EPDMS$^\dagger$\,$\uparrow$ \\
\midrule
Qwen3-VL-4B & C2R & Init after SFT
& 97.3 & 96.2 & 99.0 & 99.8 & 93.1 & 96.6 & 96.7 & 98.1 & 79.3 & 88.3 \\
Qwen3-VL-4B & Coarse-Pause-Refine (CPR) & RLVR
& \textemdash{} & \textemdash{} & \textemdash{} & \textemdash{} & \textemdash{}
& \textemdash{} & \textemdash{} & \textemdash{} & \textemdash{} & \textemdash{} \\
Qwen3-VL-4B & C2R + GRPO & RLVR
& 98.6 & 97.2 & 99.0 & 99.8 & 91.5 & 97.9 & 96.8 & 98.1 & 80.3 & 89.6 \\
Qwen3-VL-4B & C2R + SAPO & RLVR
& 98.3 & 97.4 & 98.9 & 99.8 & 92.5 & 97.5 & 96.7 & 98.1 & 80.7 & 89.7 \\
Qwen3-VL-4B & C2R + SWSAPO & RLVR
& 98.9 & 97.9 & 99.0 & 99.9 & 91.1 & 98.3 & 96.4 & 98.1 & 80.2 & 90.4 \\
\bottomrule
\end{tabular}}
\end{table}

\paragraph{SFT and RLVR.}
Table~\ref{tab:relabeling_stages} reports Prefix-Guided (A3),
Prefix-Refined (A7), and C2R-Guided (A6), following the settings
in Table~\ref{tab:formulation_sub_metrics}.
For Prefix-Refined, Prefix reasoning is re-annotated
for the refined trajectory $\tau^f$.
RLVR starts from the corresponding SFT checkpoint for A7 and A6,
using the same NAVSIM reward and training recipe.
C2R-Guided achieves higher scores than Prefix-Refined
after both SFT and RLVR.

\begin{table}[H]
\centering
\small
\caption{SFT and RLVR results for A3, A7, and A6.
A3 uses human GT as the SFT trajectory target;
A7 and A6 use the same refined trajectories $\tau^f$ selected in G2.}
\label{tab:relabeling_stages}
\begin{tabular}{@{}llrrrr@{}}
\toprule
& & \multicolumn{2}{c}{SFT} & \multicolumn{2}{c}{RLVR} \\
\cmidrule(lr){3-4}\cmidrule(l){5-6}
Setting & SFT trajectory target & PDMS & EPDMS$^\dagger$ & PDMS & EPDMS$^\dagger$ \\
\midrule
A3 Prefix-Guided & Human GT & 87.57 & 87.24 & --- & --- \\
A7 Prefix-Refined & Refined trajectory $\tau^f$ & 87.06 & 85.97 & 90.70 & 88.25 \\
A6 C2R-Guided & Refined trajectory $\tau^f$ & 89.87 & 88.28 & 92.10 & 90.40 \\
\bottomrule
\end{tabular}
\end{table}

\section{NavHard Sub-metric Results}
\label{app:navhard_sub}

Table~\ref{tab:navhard_full} provides the full
per-stage sub-metric results
for all methods evaluated on NavHard~\cite{cao2025pseudo},
complementing the compact comparison
in Table~\ref{tab:navhard}.
Each method occupies two rows
(Stage~1 and Stage~2).

\begin{table*}[t]
\centering
\caption{Full sub-metric breakdown on NavHard.
\textcolor{gray}{Gray} rows denote scorer-based methods.
$^\star$~concurrent work;
$^\ddagger$~VLA-based.
NC: No at-fault Collision,
DAC: Drivable Area Compliance,
DDC: Driving Direction Compliance,
TLC: Traffic Light Compliance,
EP: Ego Progress,
TTC: Time-to-Collision,
LK: Lane Keeping,
HC: History Comfort,
EC: Extended Comfort,
S.: stage EPDMS.}
\label{tab:navhard_full}
\newcommand{\navhardmethodsep}{\arrayrulecolor{black!18}\cmidrule(lr){3-14}\arrayrulecolor{black}}
\resizebox{\textwidth}{!}{%
\begin{tabular}{@{}lc c ccccccccc cc@{}}
\toprule
Method & Extra Data & Stage
& NC$\uparrow$ & DAC$\uparrow$ & DDC$\uparrow$ & TLC$\uparrow$
& EP$\uparrow$ & TTC$\uparrow$ & LK$\uparrow$ & HC$\uparrow$
& EC$\uparrow$ & S.$\uparrow$ & EPDMS$\uparrow$ \\
\midrule
\multirow{2}{*}{PDM-Closed}
& \multirow{2}{*}{--}
& S1
& 94.4 & 98.8 & 100.0 & 99.5
& 100.0 & 93.5 & 99.3 & 97.7
& 36.0 & -- & \multirow{2}{*}{51.3} \\
& & S2
& 88.1 & 90.6 & 96.3 & 98.5
& 100.0 & 83.1 & 73.7 & 91.5
& 25.4 & -- & \\
\midrule
\multicolumn{14}{@{}l}{\textbf{\textit{\textcolor{gray}{Scorer-Based}}}} \\
\multirow{2}{*}{\textcolor{gray}{GTRS-D}~\textcolor{gray}{\cite{li2025gtrs}}}
& \multirow{2}{*}{\textcolor{gray}{--}}
& \textcolor{gray}{S1}
& \textcolor{gray}{98.9} & \textcolor{gray}{94.9}
& \textcolor{gray}{99.1} & \textcolor{gray}{100.0}
& \textcolor{gray}{76.1} & \textcolor{gray}{98.4}
& \textcolor{gray}{93.8} & \textcolor{gray}{94.9}
& \textcolor{gray}{37.8}
& \textcolor{gray}{--} & \multirow{2}{*}{\textcolor{gray}{41.9}} \\
& & \textcolor{gray}{S2}
& \textcolor{gray}{89.9} & \textcolor{gray}{90.5}
& \textcolor{gray}{94.1} & \textcolor{gray}{99.3}
& \textcolor{gray}{77.6} & \textcolor{gray}{88.5}
& \textcolor{gray}{56.0} & \textcolor{gray}{92.0}
& \textcolor{gray}{30.2}
& \textcolor{gray}{--} & \\
\navhardmethodsep
\multirow{2}{*}{\textcolor{gray}{GuideFlow-S}~\textcolor{gray}{\cite{liu2026guideflow}}}
& \multirow{2}{*}{\textcolor{gray}{--}}
& \textcolor{gray}{S1}
& \textcolor{gray}{98.8} & \textcolor{gray}{95.5}
& \textcolor{gray}{99.1} & \textcolor{gray}{99.5}
& \textcolor{gray}{76.0} & \textcolor{gray}{99.1}
& \textcolor{gray}{94.4} & \textcolor{gray}{97.5}
& \textcolor{gray}{52.4}
& \textcolor{gray}{--} & \multirow{2}{*}{\textcolor{gray}{43.0}} \\
& & \textcolor{gray}{S2}
& \textcolor{gray}{88.8} & \textcolor{gray}{89.4}
& \textcolor{gray}{89.4} & \textcolor{gray}{98.8}
& \textcolor{gray}{80.3} & \textcolor{gray}{86.7}
& \textcolor{gray}{52.9} & \textcolor{gray}{96.9}
& \textcolor{gray}{56.9}
& \textcolor{gray}{--} & \\
\navhardmethodsep
\multirow{2}{*}{\textcolor{gray}{DriveSuprim}~\textcolor{gray}{\cite{yao2025drivesuprim}}}
& \multirow{2}{*}{\textcolor{gray}{--}}
& \textcolor{gray}{S1}
& \textcolor{gray}{98.7} & \textcolor{gray}{98.0}
& \textcolor{gray}{99.1} & \textcolor{gray}{99.8}
& \textcolor{gray}{75.9} & \textcolor{gray}{98.7}
& \textcolor{gray}{94.7} & \textcolor{gray}{97.6}
& \textcolor{gray}{49.8}
& \textcolor{gray}{--} & \multirow{2}{*}{\textcolor{gray}{44.7}} \\
& & \textcolor{gray}{S2}
& \textcolor{gray}{89.5} & \textcolor{gray}{89.6}
& \textcolor{gray}{92.9} & \textcolor{gray}{98.5}
& \textcolor{gray}{78.9} & \textcolor{gray}{86.4}
& \textcolor{gray}{55.3} & \textcolor{gray}{96.5}
& \textcolor{gray}{52.7}
& \textcolor{gray}{--} & \\
\navhardmethodsep
\multirow{2}{*}{\textcolor{gray}{GTRS-D}~\textcolor{gray}{\cite{li2025gtrs}}}
& \multirow{2}{*}{\textcolor{gray}{+SimScale}}
& \textcolor{gray}{S1}
& \textcolor{gray}{99.1} & \textcolor{gray}{98.2}
& \textcolor{gray}{99.8} & \textcolor{gray}{100.0}
& \textcolor{gray}{71.9} & \textcolor{gray}{99.3}
& \textcolor{gray}{95.6} & \textcolor{gray}{93.8}
& \textcolor{gray}{28.0}
& \textcolor{gray}{--} & \multirow{2}{*}{\textcolor{gray}{47.2}} \\
& & \textcolor{gray}{S2}
& \textcolor{gray}{92.3} & \textcolor{gray}{93.8}
& \textcolor{gray}{94.9} & \textcolor{gray}{99.3}
& \textcolor{gray}{75.4} & \textcolor{gray}{90.7}
& \textcolor{gray}{60.3} & \textcolor{gray}{95.9}
& \textcolor{gray}{37.4}
& \textcolor{gray}{--} & \\
\navhardmethodsep
\multirow{2}{*}{\textcolor{gray}{DrivoR}~\textcolor{gray}{\cite{kirby2025drivor}}}
& \multirow{2}{*}{\textcolor{gray}{--}}
& \textcolor{gray}{S1}
& \textcolor{gray}{98.8} & \textcolor{gray}{95.1}
& \textcolor{gray}{98.9} & \textcolor{gray}{100.0}
& \textcolor{gray}{72.6} & \textcolor{gray}{98.7}
& \textcolor{gray}{94.0} & \textcolor{gray}{97.6}
& \textcolor{gray}{73.3}
& \textcolor{gray}{--} & \multirow{2}{*}{\textcolor{gray}{48.3}} \\
& & \textcolor{gray}{S2}
& \textcolor{gray}{90.2} & \textcolor{gray}{88.4}
& \textcolor{gray}{91.9} & \textcolor{gray}{98.6}
& \textcolor{gray}{70.0} & \textcolor{gray}{88.0}
& \textcolor{gray}{50.1} & \textcolor{gray}{98.5}
& \textcolor{gray}{76.2}
& \textcolor{gray}{--} & \\
\navhardmethodsep
\multirow{2}{*}{\textcolor{gray}{DrivoR}~\textcolor{gray}{\cite{kirby2025drivor}}}
& \multirow{2}{*}{\textcolor{gray}{+SimScale}}
& \textcolor{gray}{S1}
& \textcolor{gray}{99.1} & \textcolor{gray}{98.2}
& \textcolor{gray}{99.3} & \textcolor{gray}{99.8}
& \textcolor{gray}{75.4} & \textcolor{gray}{98.7}
& \textcolor{gray}{94.9} & \textcolor{gray}{97.6}
& \textcolor{gray}{70.2}
& \textcolor{gray}{--} & \multirow{2}{*}{\textcolor{gray}{54.6}} \\
& & \textcolor{gray}{S2}
& \textcolor{gray}{92.3} & \textcolor{gray}{91.6}
& \textcolor{gray}{97.3} & \textcolor{gray}{99.1}
& \textcolor{gray}{75.7} & \textcolor{gray}{90.6}
& \textcolor{gray}{56.1} & \textcolor{gray}{98.4}
& \textcolor{gray}{44.7}
& \textcolor{gray}{--} & \\
\navhardmethodsep
\multirow{2}{*}{\textcolor{gray}{C2R$^\ddagger$}~{\scriptsize\textcolor{gray}{(+Scorer)}}}
& \multirow{2}{*}{\textcolor{gray}{+SimScale}}
& \textcolor{gray}{S1}
& \textcolor{gray}{98.4} & \textcolor{gray}{96.9}
& \textcolor{gray}{99.4} & \textcolor{gray}{99.3}
& \textcolor{gray}{83.2} & \textcolor{gray}{98.4}
& \textcolor{gray}{95.3} & \textcolor{gray}{97.8}
& \textcolor{gray}{68.9}
& \textcolor{gray}{84.5} & \multirow{2}{*}{\textcolor{gray}{49.6}} \\
& & \textcolor{gray}{S2}
& \textcolor{gray}{93.1} & \textcolor{gray}{86.7}
& \textcolor{gray}{94.6} & \textcolor{gray}{98.8}
& \textcolor{gray}{80.8} & \textcolor{gray}{90.1}
& \textcolor{gray}{54.4} & \textcolor{gray}{95.6}
& \textcolor{gray}{34.5}
& \textcolor{gray}{58.8} & \\
\midrule
\multicolumn{14}{@{}l}{\textbf{\textit{w/o Extra Data}}} \\
\multirow{2}{*}{DiffusionDrive~\cite{liao2025diffusiondrive}}
& \multirow{2}{*}{--}
& S1
& 96.8 & 86.0 & 98.8 & 99.3
& 84.0 & 95.8 & 96.7 & 97.6
& 79.6
& 66.7 & \multirow{2}{*}{--} \\
& & S2
& 80.1 & 72.8 & 84.4 & 98.4
& 85.9 & 76.6 & 46.4 & 96.3
& 72.8
& 40.5 & \\
\navhardmethodsep
\multirow{2}{*}{GuideFlow~\cite{liu2026guideflow}}
& \multirow{2}{*}{--}
& S1
& 96.6 & 80.5 & 96.3 & 99.3
& 82.3 & 94.9 & 91.5 & 97.7
& 67.8
& 54.9 & \multirow{2}{*}{27.1} \\
& & S2
& 87.3 & 76.7 & 88.8 & 99.2
& 84.3 & 85.1 & 49.7 & 93.1
& 44.5
& 47.9 & \\
\navhardmethodsep
\multirow{2}{*}{ReCogDrive$^\ddagger$~\cite{li2025recogdrive}}
& \multirow{2}{*}{--}
& S1
& 97.1 & 80.2 & 98.4 & 100.0
& 83.6 & 95.3 & 93.6 & 97.6
& 76.0
& 68.9 & \multirow{2}{*}{--} \\
& & S2
& 78.2 & 69.3 & 83.9 & 98.2
& 86.6 & 73.9 & 44.1 & 96.4
& 72.0
& 37.8 & \\
\navhardmethodsep
\multirow{2}{*}{DriveFine$^{\ddagger\star}$~\cite{sun2026drivefine}}
& \multirow{2}{*}{--}
& S1
& 97.6 & 90.0 & 99.1 & 99.3
& 84.9 & 96.7 & 97.3 & 97.6
& 72.0
& 74.4 & \multirow{2}{*}{--} \\
& & S2
& 82.1 & 71.3 & 84.8 & 98.4
& 88.1 & 74.3 & 47.2 & 96.8
& 72.8
& 41.0 & \\
\navhardmethodsep
\multirow{2}{*}{Curious-VLA$^{\ddagger\star}$~\cite{chen2026devilnarrowpolicyunleashing}}
& \multirow{2}{*}{--}
& S1
& 95.6 & 86.4 & 98.0 & 99.3
& 85.3 & 94.2 & 94.9 & 97.8
& 71.6
& 67.8 & \multirow{2}{*}{27.6} \\
& & S2
& 79.5 & 71.0 & 80.7 & 98.7
& 89.5 & 76.2 & 45.1 & 95.7
& 64.0
& 39.4 & \\
\navhardmethodsep
\multirow{2}{*}{\textbf{C2R$^\ddagger$}}
& \multirow{2}{*}{--}
& S1
& 97.4 & 90.9 & 98.3 & 99.8
& 87.6 & 96.0 & 96.7 & 97.8
& 68.0
& \textbf{80.1} & \multirow{2}{*}{\textbf{34.0}} \\
& & S2
& 79.7 & 71.7 & 83.1 & 98.6
& 92.5 & 75.5 & 47.3 & 94.8
& 64.2
& 41.6 & \\
\midrule
\multicolumn{14}{@{}l}{\textbf{\textit{w/ Extra Data}}} \\
\multirow{2}{*}{LTF~\cite{chitta2022transfuser}}
& \multirow{2}{*}{+SimScale}
& S1
& 98.0 & 84.4 & 98.9 & 99.6
& 83.6 & 97.8 & 96.2 & 97.8
& 80.9
& 67.5 & \multirow{2}{*}{30.2} \\
& & S2
& 83.0 & 69.4 & 90.8 & 98.7
& 91.4 & 78.1 & 59.4 & 95.2
& 43.1
& 42.4 & \\
\navhardmethodsep
\multirow{2}{*}{DiffusionDrive~\cite{liao2025diffusiondrive}}
& \multirow{2}{*}{+SimScale}
& S1
& 97.1 & 90.9 & 99.0 & 99.3
& 83.8 & 96.0 & 96.7 & 97.6
& 80.4
& 71.5 & \multirow{2}{*}{32.8} \\
& & S2
& 81.6 & 69.3 & 92.9 & 98.2
& 90.3 & 76.9 & 62.8 & 94.9
& 38.0
& 43.5 & \\
\navhardmethodsep
\multirow{2}{*}{RAP-DINO~\cite{feng2026rap3d}}
& \multirow{2}{*}{+500k raster}
& S1
& 97.1 & 94.4 & 98.8 & 99.8
& 83.9 & 96.9 & 94.7 & 96.4
& 66.2
& -- & \multirow{2}{*}{39.6} \\
& & S2
& 83.2 & 83.9 & 87.4 & 98.0
& 86.9 & 80.4 & 52.3 & 95.2
& 52.4
& -- & \\
\navhardmethodsep
\multirow{2}{*}{\textbf{C2R$^\ddagger$}}
& \multirow{2}{*}{+SimScale}
& S1
& 98.2 & 92.7 & 98.9 & 99.6
& 85.2 & 97.3 & 95.6 & 97.8
& 71.1
& \textbf{80.9} & \multirow{2}{*}{\textbf{42.8}} \\
& & S2
& 90.7 & 81.9 & 92.5 & 98.9
& 86.9 & 87.3 & 55.3 & 95.2
& 32.2
& \textbf{53.3} & \\
\bottomrule
\end{tabular}}
\end{table*}

Among the sub-metrics,
EC (Extended Comfort) exhibits the largest variance
across methods and stages,
frequently dominating the final EPDMS.
Stage~2 scores are consistently lower than Stage~1,
with DAC and LK degrading most under
the perturbed-observation setting.

\setcounter{section}{8}
\section{Behavior of Refinement}
\label{app:behavior}

\begin{figure}[t]
    \centering
    \includegraphics[width=\columnwidth]{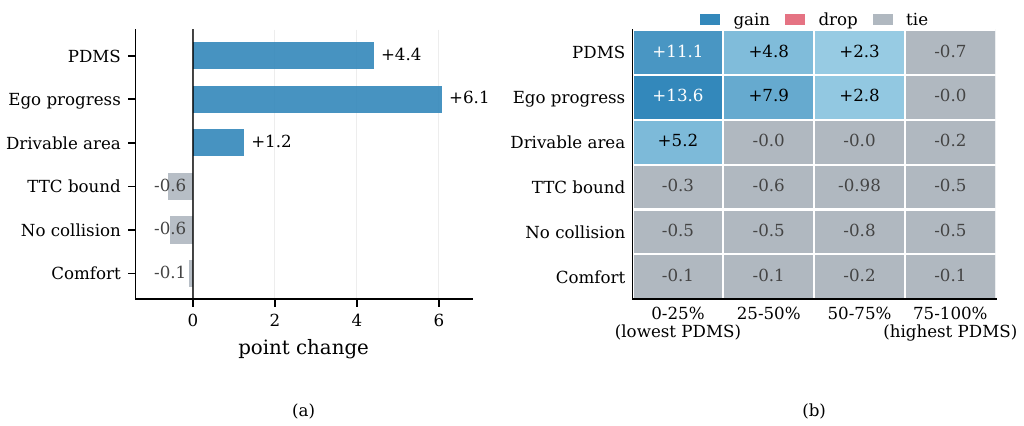}
    \vspace{-15pt}
    \caption{Coarse-to-refine mechanism analysis.
    (a)~Scene-level component deltas
    (refined $-$ coarse)
    on a 0--100 point scale;
    gray bars denote nearly unchanged
    components ($|\Delta| < 1$).
    Components not included
    in the official PDMS computation
    (lane keeping, driving direction,
    traffic light) are excluded.
    (b)~Component deltas grouped by
    initial coarse-trajectory PDMS percentile.
    The lowest-PDMS coarse trajectories
    (0--25\%)
    receive the strongest correction,
    while the highest-PDMS ones
    (75--100\%)
    are largely preserved.}
    \label{fig:app_mechanism}
\end{figure}

\paragraph{Adaptive Refinement.}
Comparing coarse and refined trajectories
within each C2R sample
(Figure~\ref{fig:app_mechanism}),
refinement acts as targeted correction
rather than uniform perturbation.
When scenes are grouped
by initial coarse-trajectory PDMS percentile,
the lowest-PDMS group
receives the largest score gain
while the highest-PDMS group
shows near-zero change,
confirming that the model
corrects weak coarse proposals
and preserves adequate ones.
The gain concentrates on ego progress;
safety-related components
(TTC, collision, comfort)
remain nearly unchanged.
This selective behavior confirms
that the coarse trajectory carries
informative structure
that the refinement stage builds upon.
This is an emergent behavior, not an explicit preservation mechanism:
neither GSRS nor the reward includes a copy gate, preservation loss,
or rule for retaining a near-optimal coarse trajectory.

\paragraph{Coarse Source during SFT.}
For Table~\ref{tab:coarse_source}(a), we generate $\tau^c$
from $\pi_{\rm warmup}$ using greedy decoding
(temperature $=0$, top-p $=1$).
We keep the refined trajectories $\tau^f$ selected in G2
and re-annotate $R^{\rm ref}$ for the new
$(\tau^c,\tau^f)$ pairs using the same VLM annotation pipeline,
then repeat I2.

\paragraph{Inference with GT Prefill.}
For Table~\ref{tab:coarse_source}(b), we evaluate the same
final RL checkpoint on NavTest.
Standard inference generates the complete C2R response.
GT prefill supplies the human-GT trajectory as $\tau^c$
in the response prefix, after which the model generates
$R^{\rm ref}$ and $\tau^f$.
We evaluate both $\tau^c$ and $\tau^f$ with PDMS.

\section{Extended Visual Attribution Gallery}
\label{app:gallery}

\begin{figure}[H]
    \centering
    \includegraphics[width=\linewidth]{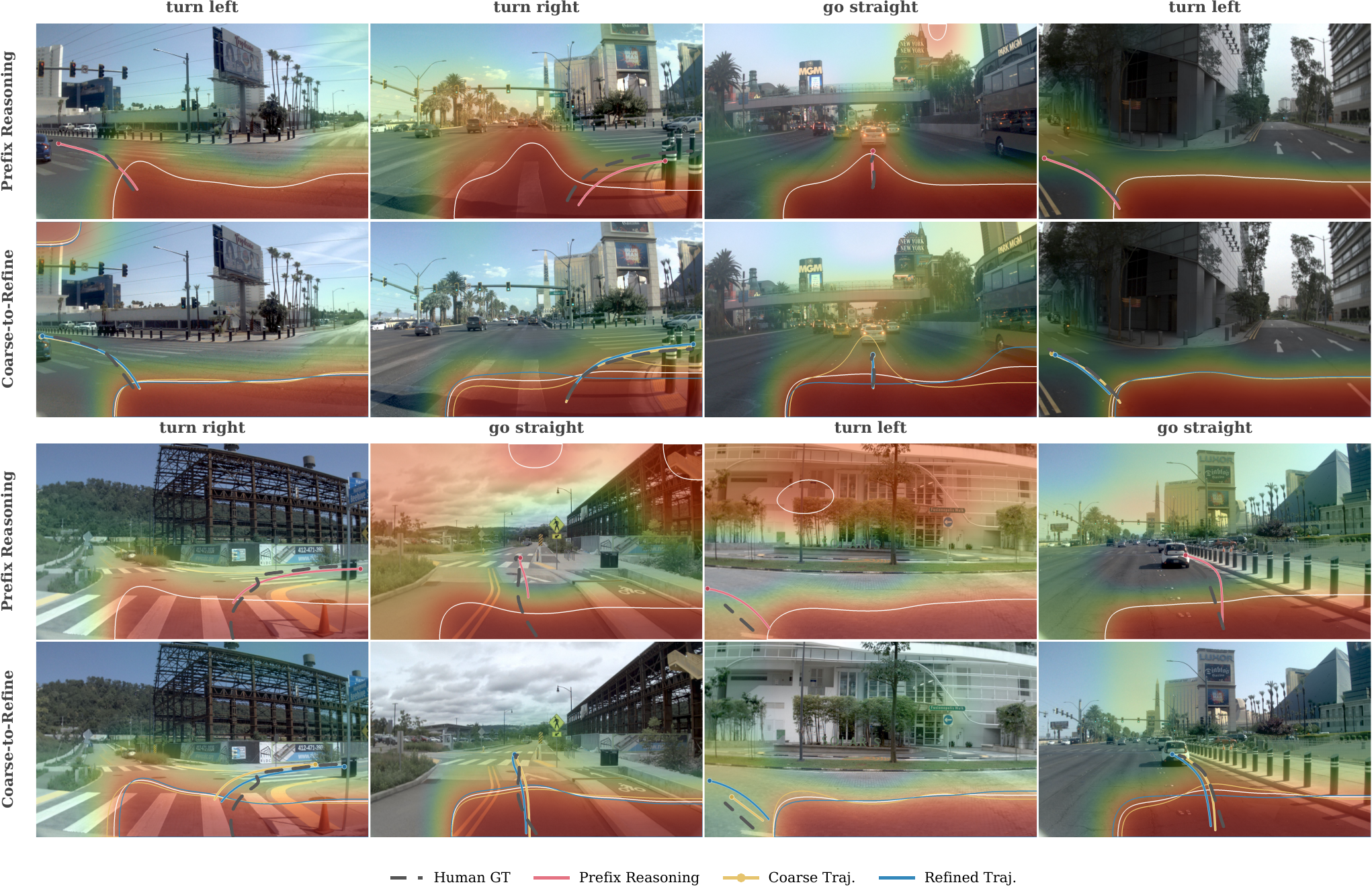}
    \vspace{-6pt}
    \caption{Extended visual attribution gallery.
    The figure shows eight matched scenes covering
    left turns, right turns, and straight driving.
    For each scene, the Prefix Reasoning row shows
    its generated trajectory and the image-reliance map
    of the explanation field;
    the C2R row shows the coarse trajectory,
    refined trajectory,
    and image-reliance map
    of the refinement explanation.
    Dashed gray denotes human GT,
    pink denotes Prefix Reasoning,
    yellow denotes the C2R coarse trajectory,
    and blue denotes the C2R refined trajectory.
    These samples qualitatively support
    the aggregate finding in Figure~\ref{fig:p6}:
    C2R's refinement explanation is more visually grounded,
    and its final trajectory uses the coarse draft
    and explanation as trajectory-revision context.}
    \label{fig:extended_gallery}
\end{figure}

Figure~\ref{fig:extended_gallery} expands the sample visualizations in
Figure~\ref{fig:gallery} to eight matched driving scenes.
The goal of this appendix is qualitative:
it makes the field-level image-reliance evidence inspectable
at the scene level,
while the aggregate measurements are reported in
Figure~\ref{fig:p6}.
Each matched scene compares Prefix Reasoning with C2R
under the same front-view observation
and high-level maneuver.
The Prefix Reasoning row overlays its predicted trajectory
and the image-reliance map for its explanation field,
whereas the C2R row overlays the coarse trajectory,
the refined trajectory,
and the image-reliance map
for the refinement explanation.

Across left turns, right turns, and straight driving,
the gallery shows the same pattern as the main analysis.
Prefix Reasoning often produces a plausible explanation field,
but the visible reliance map can be broad
or displaced from the part of the scene
that determines the final trajectory.
C2R instead evaluates a concrete coarse proposal
before predicting the final trajectory,
so its highlighted regions more often align with
trajectory-relevant road structure,
nearby vehicles,
traffic signals,
or turn geometry.
The refined trajectory is therefore best read
as a targeted correction conditioned on both
the coarse draft and the refinement explanation,
rather than as an independent second prediction
or an external post-processing step.

\section{Compatibility with Scorer-Based Methods}
\label{app:scorer}

C2R can be paired with scorer-based selection without changing the
trained policy.
For each sampled C2R response, we parse the final refined trajectory
$\tau^f$ and expose only this trajectory to the external scorer.
The coarse trajectory and refinement reasoning remain internal to the
C2R response format, so the scorer ranks candidate trajectories rather
than reasoning text.

Most ablations in this paper use NAVSIM v2 because it is the stricter
protocol for internal design comparisons.
For scorer-based selection and Best-of-N sampling, however, we follow
the NAVSIM v1 PDMS reporting protocol used by the relevant public
candidate-selection comparisons.
This keeps the candidate counts and PDMS values directly comparable to
published VLA planning tables, while the standard NAVSIM v1 sub-metrics
are included for completeness.

Table~\ref{tab:scorer_pdms} reports the corresponding NAVSIM v1
comparison.
The C2R-only row uses the default single-response inference protocol.
The scorer rows use candidate selection, with the candidate count shown
explicitly.
Under this setting, C2R paired with a learned scorer model reaches the
same PDMS as the 64-candidate scorer-model baseline while evaluating
fewer candidates per scene.
This NAVSIM v1 compatibility table is complementary to the main-text
NavHard table: there, scorer-based methods are reported in gray and
C2R paired with DrivoR is evaluated under the NavHard two-stage EPDMS
protocol.
In both cases, the interface is unchanged: C2R exposes only the parsed
final trajectory $\tau^f$ to the scorer, so scorer integration ranks
trajectories rather than C2R's internal coarse trajectory or refinement
reasoning.

\begin{table}[H]
\centering
\footnotesize
\setlength{\tabcolsep}{4.2pt}
\caption{Compatibility with scorer-based selection on NAVSIM v1
NavTest.
The columns follow the same sub-metric order as the main NAVSIM v1
table.
Cand. is the number of candidate trajectories scored per scene.}
\label{tab:scorer_pdms}
\begin{tabular}{lccccccr}
\toprule
Method & Cand. & NC$\uparrow$ & DAC$\uparrow$ & EP$\uparrow$
& TTC$\uparrow$ & C$\uparrow$ & PDMS$\uparrow$ \\
\midrule
C2R & 1 & 98.8 & 97.9 & 89.0 & 95.4 & 100.0 & 92.1 \\
DrivoR~\cite{kirby2025drivor}
& 64 & 99.0 & 98.9 & 90.0 & 96.7 & 100.0 & 93.7 \\
C2R + DrivoR
& 16 & 99.1 & 98.9 & 90.5 & 96.3 & 100.0 & 93.7 \\
\bottomrule
\end{tabular}
\end{table}

\section{Best-of-N Sampling}
\label{app:best_of_n}

Best-of-N is a direct scorer-selection protocol for autoregressive
text-waypoint generation.
Given the same scene input, we sample $N$ stochastic complete
responses, parse the final refined trajectory $\tau^f$ from each
response, score the parsed trajectories with the NAVSIM v1 PDMS
scorer, and return the highest-scored trajectory.
Following the NAVSIM v1 Best-of-N setting used in prior VLA planning
comparisons, all rows in Table~\ref{tab:bon_pdms} use $N=6$
candidates per scene.
Each candidate is still produced in one autoregressive C2R pass;
Best-of-N adds selection over sampled candidates, not another
refinement loop.

Best-of-N evaluates the quality of sampled candidates through oracle selection.
It uses the benchmark scorer after candidates have been generated,
analogous to how pass@$k$ in language-model evaluation measures whether
a correct solution appears among multiple samples.
Therefore, Best-of-N reveals an upper-bound property of the sampled
candidate set.
By contrast, a learned scorer model can be used at inference time to
rank candidate trajectories without access to the benchmark oracle.

Table~\ref{tab:bon_pdms} compares Best-of-N results under the NAVSIM
v1 protocol, using the same sub-metrics as the main NAVSIM v1 table.
Although the main ablations are generally reported on NAVSIM v2,
we use NAVSIM v1 here because published Best-of-N rows for VLA
planning are most commonly available under the NAVSIM v1 PDMS
protocol.
The baseline rows report Best-of-N results under the settings reported
by the cited methods.
Relative to the single-response C2R result in
Table~\ref{tab:scorer_pdms}, oracle
selection increases PDMS from 92.1 to 95.3.

\begin{table}[H]
\centering
\footnotesize
\setlength{\tabcolsep}{3.2pt}
\caption{Best-of-N comparison on NAVSIM v1 NavTest.
The $N$ column is the number of sampled candidates per scene.
The metric columns follow the same sub-metric order as
the main NAVSIM v1 table.}
\label{tab:bon_pdms}
\resizebox{\textwidth}{!}{%
\begin{tabular}{lllllcccccc}
\toprule
Method & Selection & $N$ & Base Model & Sensors
& NC$\uparrow$ & DAC$\uparrow$ & EP$\uparrow$
& TTC$\uparrow$ & C$\uparrow$ & PDMS$\uparrow$ \\
\midrule
DriveVLA-W0~\cite{li2025drivevlaw0}
& BoN & 6 & Emu3-8B & 1$\times$C
& 99.3 & 97.4 & 88.3 & 97.0 & 99.9 & 93.0 \\
AutoVLA~\cite{zhou2025autovla}
& BoN & 6 & Qwen2.5-VL-3B & 3$\times$C
& 99.1 & 98.8 & 87.9 & 97.2 & 100.0 & 92.1 \\
AdaThinkDrive~\cite{luo2025adathinkdrive}
& BoN & 6 & InternVL3-8B & 1$\times$C
& 99.1 & 98.8 & 87.9 & 95.2 & 100.0 & 93.0 \\
C2R
& BoN & 6 & Qwen3-VL-4B & 1$\times$C
& 99.2 & 98.8 & 93.8 & 96.9 & 100.0 & 95.3 \\
\bottomrule
\end{tabular}}
\end{table}

\section{Computational Overhead}
\label{app:efficiency}

C2R introduces additional output tokens, but it keeps planning in a
single autoregressive call.
Each rollout emits the coarse trajectory, the refinement reasoning, and
the refined trajectory together, after which the planner consumes only
the parsed refined trajectory $\tau^f$.
The extra cost over Prefix Reasoning is therefore mainly longer response
decoding, not a second image pass, an external planner, or multi-turn
feedback.

\paragraph{Profiling Setup.}
Table~\ref{tab:latency_setup} gives the settings for the Prefix--C2R
comparison and C2R serving optimization. The Prefix checkpoint is
Prefix-Guided. Each policy uses its corresponding training-format
profiling subset. We report arithmetic means over measured requests.
Client timing starts after image preprocessing and request-body creation.
Prefill and decode use server measurements; the IO column is the
remaining client time. Field timings use streamed chunk arrival boundaries.
The C2R reasoning field includes object and behavior fields, explanation,
field names, and the JSON syntax between the two trajectory blocks.
The reported trajectory and reasoning fields exclude the response prefix
and suffix, so their sum need not equal server decode time.

\begin{table}[H]
\centering
\small
\caption{Settings for Prefix--C2R profiling and C2R serving acceleration.
Both BF16 profiles use the same server and generation settings.
The optimized run retains the original C2R prompt and image/text order.}
\label{tab:latency_setup}
\begin{tabular}{@{}p{0.29\linewidth}p{0.65\linewidth}@{}}
\toprule
Setting & Value \\
\midrule
Hardware / server & One NVIDIA H20; one vLLM 0.26.0 instance; tensor parallelism 1 \\
Execution & Batch size 1; strictly serial requests \\
Sampling & 3 warmup requests, then 100 measured requests per profile \\
Generation & Greedy; maximum 768 output tokens \\
BF16 serving & O3 compilation, FlashAttention 3, asynchronous scheduling; prefix cache disabled \\
Speculative decoding & GPU n-gram, 8 draft tokens, lookup range 2--5; enabled in both BF16 and optimized runs \\
Optimized serving & Static FP8 W8A8, explicit compiler fusions, full CUDA graphs, prefix cache enabled \\
FP8 scope & Language-model linear layers; visual tower and output head remain BF16 \\
Calibration & 32 existing C2R prompts for static activation scales \\
Timing & Client request wall time after preprocessing; server prefill/decode; streaming field boundaries \\
Summary & Arithmetic mean over measured requests \\
\bottomrule
\end{tabular}
\end{table}

\paragraph{Prefix--C2R Inference Profiling.}
Table~\ref{tab:efficiency_latency}(b) reports output length and timing
for both policies. The latency increment is concentrated in decoding;
refinement reasoning is C2R's largest individual decoding field.

\paragraph{Serving Acceleration.}
Table~\ref{tab:efficiency_latency}(c) compares BF16 serving with the
FP8 optimized configuration in Table~\ref{tab:latency_setup}.
The optimized configuration accelerates the same response formulation.

We report latency under serial inputs, measured as wall-clock seconds
per evaluated scene.
Table~\ref{tab:efficiency_latency} follows the standard text-waypoint
VLA latency convention and compares autoregressive text-waypoint methods,
followed by Prefix--C2R inference profiling and serving acceleration.
C2R takes 1.98s per scene in this setting, while AutoVLA's
text-waypoint dual-system path takes 9.31s.
The comparison covers single-rollout inference with text waypoints.
C2R uses one camera view and a single autoregressive response.
Latency depends on the hardware, serving backend, batching, and
decoding configuration of each method.

Best-of-N and scorer-based selection add candidate generation on top of
this single-rollout path.
For a fixed scene, the candidates share the same image, navigation
command, ego state, and prompt prefix.
Modern inference backends, such as vLLM-style serving systems, are
designed to exploit exactly this structure through prefix caching and
KV-cache reuse:
the shared visual input and prompt prefix can be prefetched once, while
multiple stochastic continuations branch from the cached state.
Thus multi-candidate C2R does not require naively repeating the full
image-and-prompt computation for every candidate.
Its marginal cost is dominated by response-suffix decoding and
trajectory scoring, which makes candidate selection much cheaper than
independent full forward passes.
In Appendix~\ref{app:scorer}, C2R with a learned scorer uses 16 scored
candidates, compared with 64 candidates for the DrivoR scorer baseline.
The reported multi-candidate settings are therefore candidate
multipliers on the same planning interface:
standard C2R uses one response per scene, Best-of-N samples six
responses, and scorer integration uses 16 C2R candidates.
With caching-aware serving, these multipliers are strongly amortized.
Table~\ref{tab:multi_rollout_latency} reports the p50 measurements
for multi-candidate generation with shared scene prefixes.
With the shared scene prefix cached, additional stochastic
continuations mainly pay response-suffix decoding and scoring.

\begin{table}[H]
\centering
\small
\caption{Multi-candidate generation with shared scene prefixes and
cache reuse. Total latency is p50; overhead and throughput are relative
to the single-rollout measurement in this experiment. This is a separate
measurement from the serial-request means in Table~\ref{tab:efficiency_latency}.}
\label{tab:multi_rollout_latency}
\begin{tabular}{@{}rrrrr@{}}
\toprule
Rollouts & Total (s) & Overhead & Throughput & Seconds / rollout \\
\midrule
6 & 2.21 & +11.6\% & 5.4$\times$ & 0.37 \\
16 & 2.37 & +19.7\% & 13.4$\times$ & 0.15 \\
\bottomrule
\end{tabular}
\end{table}

\begin{table}[H]
\centering
\footnotesize
\setlength{\tabcolsep}{3.5pt}
\caption{Serial inference latency at batch size 1.
(a) Autoregressive text-waypoint methods under their respective
inference configurations.
(b) Prefix-Guided--C2R inference profiling with the same Qwen3-VL-4B backbone.
(c) C2R serving acceleration with settings in Table~\ref{tab:latency_setup}.
Times are seconds per request; (b) and (c) use the timing definitions above;
token counts are per-response averages.}
\label{tab:efficiency_latency}
\textbf{(a) Autoregressive text-waypoint comparison}\\[3pt]
\begin{tabular}{@{}llcrr@{}}
\toprule
Method & Backbone & Cameras & Latency (s) $\downarrow$ & PDMS $\uparrow$ \\
\midrule
OneVL AR, answer only~\cite{lu2026xiaomionevl} & Qwen3-VL-4B & 1 & 4.49 & 87.5 \\
OneVL AR, CoT + answer~\cite{lu2026xiaomionevl} & Qwen3-VL-4B & 1 & 6.58 & 88.3 \\
Curious-VLA~\cite{chen2026devilnarrowpolicyunleashing} & Qwen2.5-VL-3B & 1 & 1.57 & 90.3 \\
AutoVLA~\cite{zhou2025autovla} & Qwen2.5-VL-3B & 3 & 9.31 & 89.1 \\
Prefix-Guided & Qwen3-VL-4B & 1 & 1.50 & 87.57 \\
C2R & Qwen3-VL-4B & 1 & 1.98 & 92.1 \\
\bottomrule
\end{tabular}

\medskip
\textbf{(b) Inference profiling}\\[3pt]
\begin{tabular}{@{}lrrrrrrrr@{}}
\toprule
Formulation & Tokens & Coarse & Reasoning & Final & Prefill & Decode & IO & Total \\
\midrule
Prefix-Guided & 365.56 & --- & 0.887 & 0.477 & 0.094 & 1.384 & 0.022 & 1.500 \\
C2R & 576.30 & 0.462 & 0.978 & 0.369 & 0.091 & 1.868 & 0.023 & 1.982 \\
\bottomrule
\end{tabular}

\medskip
\textbf{(c) Serving acceleration}\\[3pt]
\begin{tabular}{@{}lrrrrrr@{}}
\toprule
Configuration & Tokens & Prefill & Decode & IO & Total & Speedup \\
\midrule
BF16 & 576.30 & 0.091 & 1.868 & 0.023 & 1.982 & 1.000$\times$ \\
FP8 optimized & 577.52 & 0.058 & 1.465 & 0.016 & 1.539 & 1.288$\times$ \\
\bottomrule
\end{tabular}
\end{table}

\section{Prefix vs.\ Coarse-to-Refine: Additional Analysis}
\label{app:mechanism_comparison}

\begin{figure}[H]
    \centering
    \includegraphics[width=\linewidth]{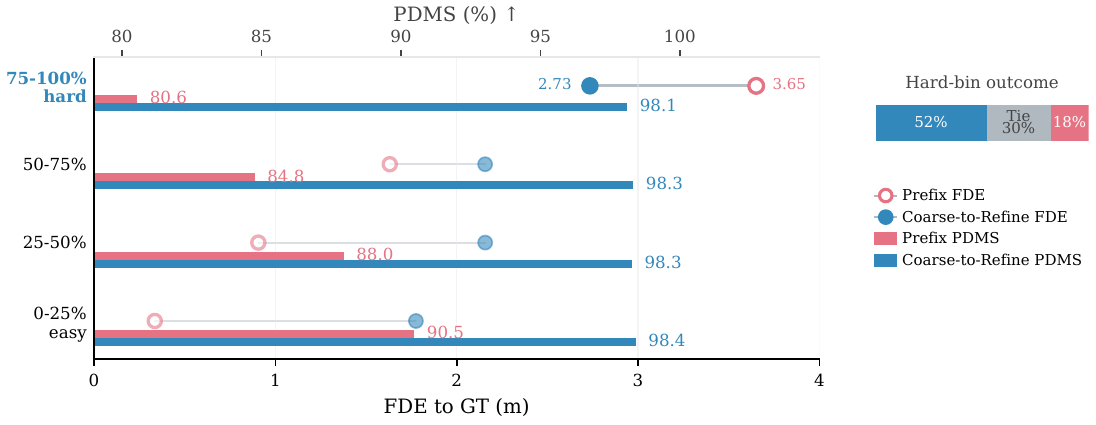}
    \vspace{-6pt}
    \caption{Difficulty-conditioned final-output comparison between
    Prefix Reasoning and C2R on a randomly sampled validation subset.
    Examples are sorted by Prefix Reasoning FDE to human GT and split
    into four equal-size bins from easiest (0--25\%) to hardest
    (75--100\%).
    Circles show mean FDE to human GT; bars show mean PDMS for the same
    final trajectories.
    C2R keeps nearly constant PDMS across the Prefix-defined difficulty
    bins (98.1--98.4) and a comparatively stable FDE range
    (1.78--2.73 m), while Prefix Reasoning drops from 90.5 to 80.6 PDMS
    and its FDE increases from 0.34 m to 3.65 m.
    The hardest-bin outcome strip reports per-example FDE wins, ties,
    and losses for C2R relative to Prefix Reasoning.
    FDE measures endpoint proximity to human GT, while PDMS evaluates
    planning quality.}
    \label{fig:prefix_c2r_quartile}
\end{figure}

Figure~\ref{fig:prefix_c2r_quartile} provides a
difficulty-conditioned diagnostic of the final trajectories produced by
Prefix Reasoning and C2R.
This analysis uses a randomly sampled validation subset.
We sort validation examples by the FDE of the Prefix Reasoning
trajectory to human GT and split them into four equal-size bins.
The left panel reports, for each bin, the mean FDE to human GT and the
mean PDMS of the final Prefix trajectory and the final C2R refined
trajectory.
The right panel expands the hardest Prefix bin into per-example FDE
outcomes.

The comparison highlights a difference between direct prediction and
trajectory revision.
Prefix Reasoning can be close to the human endpoint in the easiest bins,
but its FDE and PDMS degrade as the same model's Prefix-FDE difficulty
increases.
C2R is less sensitive to this Prefix-defined difficulty split: its PDMS
remains nearly flat across bins (98.1--98.4), and its mean FDE stays in
a narrower range (1.78--2.73 m).
In the hardest Prefix bin, C2R has lower mean FDE than Prefix Reasoning
(2.73 m vs.\ 3.65 m) and is better or tied on 82\% of examples.
This pattern is consistent with the C2R formulation: the final trajectory
is generated after the model has committed to a coarse proposal and a
refinement explanation, making the prediction a concrete revision rather
than a direct trajectory emitted after prefix reasoning alone.

FDE measures endpoint proximity to a human trajectory and is useful for
describing geometric mismatch, but it is not the only or necessarily the
best criterion for driving trajectory quality.
NAVSIM PDMS evaluates the planning trajectory through the official
score terms used in the benchmark, so the stable C2R PDMS across
Prefix-defined difficulty bins is the stronger evidence that C2R
preserves planning quality even when exact endpoint matching varies.

\clearpage
\section*{NeurIPS Paper Checklist}

\begin{enumerate}

\item {\bf Claims}
    \item[] Question: Do the main claims made in the abstract and introduction accurately reflect the paper's contributions and scope?·
    \item[] Answer: \answerYes{} %
    \item[] Justification: The contributions, including C2R framework, the two-stage training pipeline and SOTA results are clearly stated in the Abstract and Introduction. The experimental results in Section \ref{sec:exp} and \ref{sec:analysis} directly support these claims.

\item {\bf Limitations}
    \item[] Question: Does the paper discuss the limitations of the work performed by the authors?
    \item[] Answer: \answerYes{} %
    \item[] Justification: We discuss the limitations in Section \ref{sec:conclusion}, specifically noting that the current data construction relies on rule-based scoring and highlighting potential future work on learnable scorers.

\item {\bf Theory assumptions and proofs}
    \item[] Question: For each theoretical result, does the paper provide the full set of assumptions and a complete (and correct) proof?
    \item[] Answer: \answerNA{} %
    \item[] Justification: This is an empirical study focused on model architecture and training strategies, which does not contain formal mathematical theorems or proofs.

    \item {\bf Experimental result reproducibility}
    \item[] Question: Does the paper fully disclose all the information needed to reproduce the main experimental results of the paper to the extent that it affects the main claims and/or conclusions of the paper (regardless of whether the code and data are provided or not)?
    \item[] Answer: \answerYes{} %
    \item[] Justification: We detail the model architecture in Section \ref{sec:method} and the experimental setup in  Section \ref{sec:exp}. And the comprehensive hyperparameter settings and  training schedules are provided in Appendix \ref{app:impl}. The data construction pipeline (GSRS) is extensively detailed in Appendix \ref{app:gsrs}.

\item {\bf Open access to data and code}
    \item[] Question: Does the paper provide open access to the data and code, with sufficient instructions to faithfully reproduce the main experimental results, as described in supplemental material?
    \item[] Answer: \answerYes{} %
    \item[] Justification: We utilize publicly available benchmarks (NAVSIM and NavHard). The code and the data construction pipeline will be released following the review phase.

\item {\bf Experimental setting/details}
    \item[] Question: Does the paper specify all the training and test details (e.g., data splits, hyperparameters, how they were chosen, type of optimizer) necessary to understand the results?
    \item[] Answer: \answerYes{} %
    \item[] Justification: Training details, including the use of SFT and RLVR, are described in Section \ref{sec:il} and \ref{sec:rlvr}. Evaluation metrics are defined in Section \ref{sec:setup} and Appendix \ref{app:metrics}. Further technical configurations are detailed in Appendix \ref{app:impl}.

\item {\bf Experiment statistical significance}
    \item[] Question: Does the paper report error bars suitably and correctly defined or other appropriate information about the statistical significance of the experiments?
    \item[] Answer: \answerNo{} %
    \item[] Justification: Due to the extreme computational cost of training 4B-class VLA models and  performing extensive closed-loop evaluations, we report results from  single representative runs, consistent with standard practice in the  field. However, the performance improvements are validated through comprehensive experiments across multiple benchmarks (NAVSIM v1, v2, and NavHard).

\item {\bf Experiments compute resources}
    \item[] Question: For each experiment, does the paper provide sufficient information on the computer resources (type of compute workers, memory, time of execution) needed to reproduce the experiments?
    \item[] Answer: \answerYes{} %
    \item[] Justification: Information regarding GPU types, total training hours, and software environment is provided in Appendix \ref{app:impl}.
    
\item {\bf Code of ethics}
    \item[] Question: Does the research conducted in the paper conform, in every respect, with the NeurIPS Code of Ethics \url{https://neurips.cc/public/EthicsGuidelines}?
    \item[] Answer: \answerYes{} %
    \item[] Justification: We have reviewed the NeurIPS Ethics Guidelines and confirm that our research, which focuses on enhancing autonomous driving safety using public datasets, complies with all standards.

\item {\bf Broader impacts}
    \item[] Question: Does the paper discuss both potential positive societal impacts and negative societal impacts of the work performed?
    \item[] Answer: \answerYes{}
    \item[] Justification: C2R improves trajectory planning quality,
    contributing to safer autonomous driving.
    However, all experiments are conducted in simulation
    (the NAVSIM closed-loop benchmark);
    real-world deployment requires additional safety validation
    and regulatory compliance beyond the scope of this work.
    
\item {\bf Safeguards}
    \item[] Question: Does the paper describe safeguards that have been put in place for responsible release of data or models that have a high risk for misuse (e.g., pre-trained language models, image generators, or scraped datasets)?
    \item[] Answer: \answerNA{} %
    \item[] Justification: This research focuses on trajectory planning within a simulated environment using public datasets. The model is not deployed on real-world vehicles, and the study does not involve the release of sensitive personal or biological data.

\item {\bf Licenses for existing assets}
    \item[] Question: Are the creators or original owners of assets (e.g., code, data, models), used in the paper, properly credited and are the license and terms of use explicitly mentioned and properly respected?
    \item[] Answer: \answerYes{} %
    \item[] Justification: All used datasets (NAVSIM, nuPlan) and base models (Qwen-VL) are properly cited. License details for these assets are provided in Appendix \ref{app:impl}.

\item {\bf New assets}
    \item[] Question: Are new assets introduced in the paper well documented and is the documentation provided alongside the assets?
    \item[] Answer: \answerYes{} %
    \item[] Justification: We introduce the GSRS data synthesis pipeline in Section \ref{sec:il}, which is documented with details in Appendix \ref{app:gsrs}. This asset will be made public alongside our code release.

\item {\bf Crowdsourcing and research with human subjects}
    \item[] Question: For crowdsourcing experiments and research with human subjects, does the paper include the full text of instructions given to participants and screenshots, if applicable, as well as details about compensation (if any)? 
    \item[] Answer: \answerNA{} %
    \item[] Justification: This research does not involve human subjects, crowdsourcing, or personal data collection.

\item {\bf Institutional review board (IRB) approvals or equivalent for research with human subjects}
    \item[] Question: Does the paper describe potential risks incurred by study participants, whether such risks were disclosed to the subjects, and whether Institutional Review Board (IRB) approvals (or an equivalent approval/review based on the requirements of your country or institution) were obtained?
    \item[] Answer: \answerNA{} %
    \item[] Justification: This work does not involve any human subjects.

\item {\bf Declaration of LLM usage}
    \item[] Question: Does the paper describe the usage of LLMs if it is an important, original, or non-standard component of the core methods in this research? Note that if the LLM is used only for writing, editing, or formatting purposes and does \emph{not} impact the core methodology, scientific rigor, or originality of the research, declaration is not required.
    \item[] Answer: \answerYes{}
    \item[] Justification: Qwen3-VL-235B is used
    in the GSRS data synthesis pipeline
    for annotating chain-of-thought reasoning
    (Appendix~\ref{app:llm_usage}).
    LLMs were also used for writing assistance.

\end{enumerate}

\end{document}